\documentclass{article}

\usepackage{microtype}
\usepackage{graphicx}
\usepackage{booktabs}
\usepackage{rotating}
\usepackage{adjustbox}
\usepackage{array}
\usepackage{hyperref}

\usepackage[preprint]{icml2027}

\usepackage{amsmath,amssymb,amsthm,bm}

\newtheorem{proposition}{Proposition}

\newcommand{\dy}{\Delta y}
\newcommand{\gbar}{\bar{\bm{g}}}

\newcommand{\inlineeq}[1]{\refstepcounter{equation}\label{#1}~(Eq.~\theequation)}  
\newenvironment{tightItemize}{
    \begin{itemize}
        \setlength{\itemsep}{0pt}
        \setlength{\parskip}{0pt}
        \setlength{\parsep}{0pt}

}{\end{itemize}
}

\icmltitlerunning{How, Not What: Named Concept Attribution for GFM Embeddings}

\begin{document}

\twocolumn[
  \icmltitle{How, Not What: Attributing Downstream Predictions to Named\\ Concepts in Geospatial Foundation Model Embeddings}

  \begin{icmlauthorlist}
    \icmlauthor{Yuya Kawakami}{ucd}
    \icmlauthor{Kwan-Liu Ma}{ucd}
  \end{icmlauthorlist}

  \icmlaffiliation{ucd}{University of California, Davis, CA, USA}
  \icmlcorrespondingauthor{Yuya Kawakami}{ykawakami@ucdavis.edu}

  \icmlkeywords{feature attribution, concept-based explanation, geospatial foundation models, expected gradients}

 \vskip 0.3in
]

\printAffiliationsAndNotice{}

\begin{abstract}
Geospatial foundation models (GFMs) are increasingly used as frozen representations for downstream prediction, but their embedding dimensions lack direct physical meaning, making standard feature attribution difficult to interpret. We introduce \textbf{Geospatial Concept Attribution (GCA)}, a method for explaining not \textit{what} GFM embeddings encode, but \textit{how} trained models use them to make predictions. GCA re-expresses expected gradients along Geospatial Concept Vectors (GCVs), directions fitted from labeled geospatial covariates. To obtain compact, additive explanations, we greedily select a subset of concepts and orthonormalize their directions using symmetric Löwdin orthonormalization. This yields concept-level contributions that sum to the model attribution within the selected span, while explicitly accounting for the unexplained residual. GCA provides local explanations at individual locations, global explanation across the trained region, and attribution regimes, groups of locations that share similar attribution patterns. Across five GFMs and two geographic regions, a median of four to nine concepts captures 78–95\% of attribution variance for 17 regression targets and 71–88\% for 19 classification targets. By shifting the focus from what GFMs encode to how downstream models use their representations, GCA makes geospatial predictions interpretable in terms of named properties of the Earth's surface.

\end{abstract}

\section{Introduction}
Geospatial foundation models (GFMs) learn general-purpose embeddings of the Earth’s surface from large collections of satellite and other Earth observation data
\citep{alphaearth,szwarcman2026prithvi}. These embeddings are increasingly used
as inputs to downstream models for tasks such as crop yield, biomass and land
cover \citep{ma_harvesting_2026,feng2026tessera,szwarcman2026prithvi}.

However, explaining such downstream models is difficult because dimensions of embeddings generally lack direct physical meaning. 
Feature attribution methods such as
integrated gradients \citep{sundararajan2017} and SHAP \citep{lundberg2017} provide complete attributions: their contributions sum to the difference between a prediction and a baseline. But, they assign these contributions to individual embedding dimensions, which are not readily interpretable in physical terms.
Existing analyses of GFM embeddings instead
characterize \emph{what} a representation encodes, through benchmarks, linear probes or sparse dictionaries \citep{ benavides2026alphaearth,rahman_physically_2026,benson2026geosae}.  But knowing \textit{what} information is present in a representation does not reveal \textit{how} a particular downstream model uses it to make its predictions.
As GFMs are adopted across a wide range of applications, including critical domains such as natural hazard assessment, the opacity of trained models raises questions about whether their predictions can be trusted and communicated to a wider audience and the public.

Existing concept-based methods address neighboring questions. A linear probe
shows that an embedding encodes a concept, not that a trained model relies on
it. Sensitivity scores along concept directions
\citep{kim2018tcav,schrouff2021best} count overlapping directions more than
once, and post-hoc concept bottleneck models \citep{yuksekgonul2023pcbm}
explain a surrogate.
Interpretable basis decomposition \citep{zhou2018ibd} decomposes a gradient additively along concept vectors. GCA builds on it for GFM embeddings, with concepts selected by the attribution variance they explain, a symmetric split of what overlapping concepts share, and a reported remainder.

We adapt this line of work to GFM embeddings as \textbf{Geospatial Concept Attribution
(GCA)}, which decomposes the attribution of a trained downstream model into
contributions of named properties of the land surface. GCA re-expresses expected gradients
\citep{erion2021} along \emph{geospatial concept vectors}, directions in the
embedding fitted from labeled covariates \citep{kim2018tcav,graziani2018rcv}.
GCA identifies the named directions that a trained model follows and their
relative weight. By decomposing downstream model predictions built on geospatial foundation model embeddings, we allow stakeholders to inspect the model's behavior in terms that they can understand aiding in increasing transparency and trust.
Our contributions are as follows.
\begin{tightItemize}
\item \textbf{Geospatial Concept Attribution (GCA).} An adaptation of additive
concept decomposition to GFM embeddings. It combines expected gradients,
concept vectors and greedy basis selection
\citep{erion2021,kim2018tcav,zhou2018ibd} into a decomposition along
L\"owdin-orthonormalized geospatial concept vectors, whose contributions sum
exactly to the attribution within the span of the selected concepts, with the
remainder outside it reported.
\item \textbf{Compact explanations at three levels.} Our greedy selection adds
the concept with the largest gain in fidelity until the gain falls below a
threshold. Local contributions (per
location), attribution regimes (per group of locations) and global shares (per
model), which sum to the fidelity, are derived from the same contribution maps and are therefore
consistent by construction.
\item \textbf{A study of five GFMs over two regions.} We attribute and explain
downstream models on AlphaEarth, TESSERA, TerraMind, Prithvi and Clay over
California and Texas, with $17$ regression and $19$ classification targets in
each region drawn from prior evaluations of embeddings. A
median of four to eight named concepts explains $78$--$95\%$ of the
attribution variance of the regression models, and we test the explanations by
deletion, perturbation, planted concepts and redrawn baselines
(Sections~\ref{sec:main}--\ref{sec:example}).
\end{tightItemize}

\section{Related Work}
\paragraph{Concept-based explanation.}
TCAV \citep{kim2018tcav} defines concept activation vectors as directions in
activation space fitted from labeled examples and measures model sensitivity
along them. Interpretable Basis Decomposition \citep{zhou2018ibd} writes the class weight
vector of an image classifier, or the local gradient of each image, as a
positive combination of concept vectors chosen greedily by least squares,
which splits the class score into one term per concept and a residual. We
adopt this additive form. GCA applies it to an attribution that is complete
relative to data baselines, selects concepts by the attribution variance they
explain over the data, and reads overlapping concepts along their L\"owdin
directions with signed contributions. Post-hoc concept bottleneck models
\citep{yuksekgonul2023pcbm}, unlike concept bottleneck models built into the
predictor \citep{koh2020cbm}, project the embedding of a trained backbone onto
concept vectors and fit a sparse linear predictor on the projections, which
yields a new, interpretable model. GCA leaves the trained model
unchanged and explains it, and we compare with a PCBM fitted to the model's
output (Section~\ref{sec:compare}). ConceptSHAP \citep{yeh2020completeness}
divides among the concepts, by Shapley values, a score of how completely a
concept set accounts for the model's accuracy. We decompose the model's
attribution itself into one contribution map per concept and keep the
remainder at every location. Concepts can also be discovered from a model's
activations without labels \citep{ghorbani2019ace}. We use labeled covariates so
that every direction has a name.

Our per-concept contribution is equivalent to the Integrated Conceptual
Sensitivity of \citet{schrouff2021best}, averaged over data baselines. They
apply it at a hidden layer of an image classifier, score concepts one at a
time, and note that the scores are not complete. Concept Gradient
\citep{bai2023conceptgradient}, regression concept vectors
\citep{graziani2018rcv} and attribution to sparse-dictionary features
\citep{marks2024sparse} also score concepts one at a time. We apply the
contribution at the embedding of a foundation model and use it as an additive
decomposition of the downstream prediction, with the remainder reported.

\paragraph{Feature attribution.}
Path methods \citep{sundararajan2017,erion2021} and Shapley-value methods
\citep{lundberg2017} are additive and sum to the change in output relative to
the baseline, but return one number per unnamed dimension of an embedding. We
build on expected gradients \citep{erion2021}, whose completeness makes our
starting decomposition exact. Integrated gradients are sensitive to the
baseline \citep{sturmfels2020baselines}, and we measure that sensitivity at
the level of the selected concept set (Section~\ref{sec:stab}).

\paragraph{Interpreting geospatial foundation models.}
Probing studies relate embedding dimensions to land cover and environmental
variables \citep{benavides2026alphaearth,rahman_physically_2026},
and sparse autoencoders decompose Earth embeddings and location encoders into
features designed to be approximately monosemantic \citep{benson2026geosae,betti2026earthembedding}.
These methods describe what a representation contains, independently of any
predictor, and we explain the same models through such a dictionary in
Section~\ref{sec:compare}. To our knowledge none attributes a trained
downstream model's predictions to named concepts in the embedding, which is
a concern given increasing calls for explainable GeoAI
\citep{hsu2023explainable,roussel2025glocal,suri2026fidelity,zhu2026foundations, kawakami2026deluge}.

\section{Method}
\label{sec:method}
\begin{figure*}[t]
  \begin{center}
  \includegraphics[width=\textwidth]{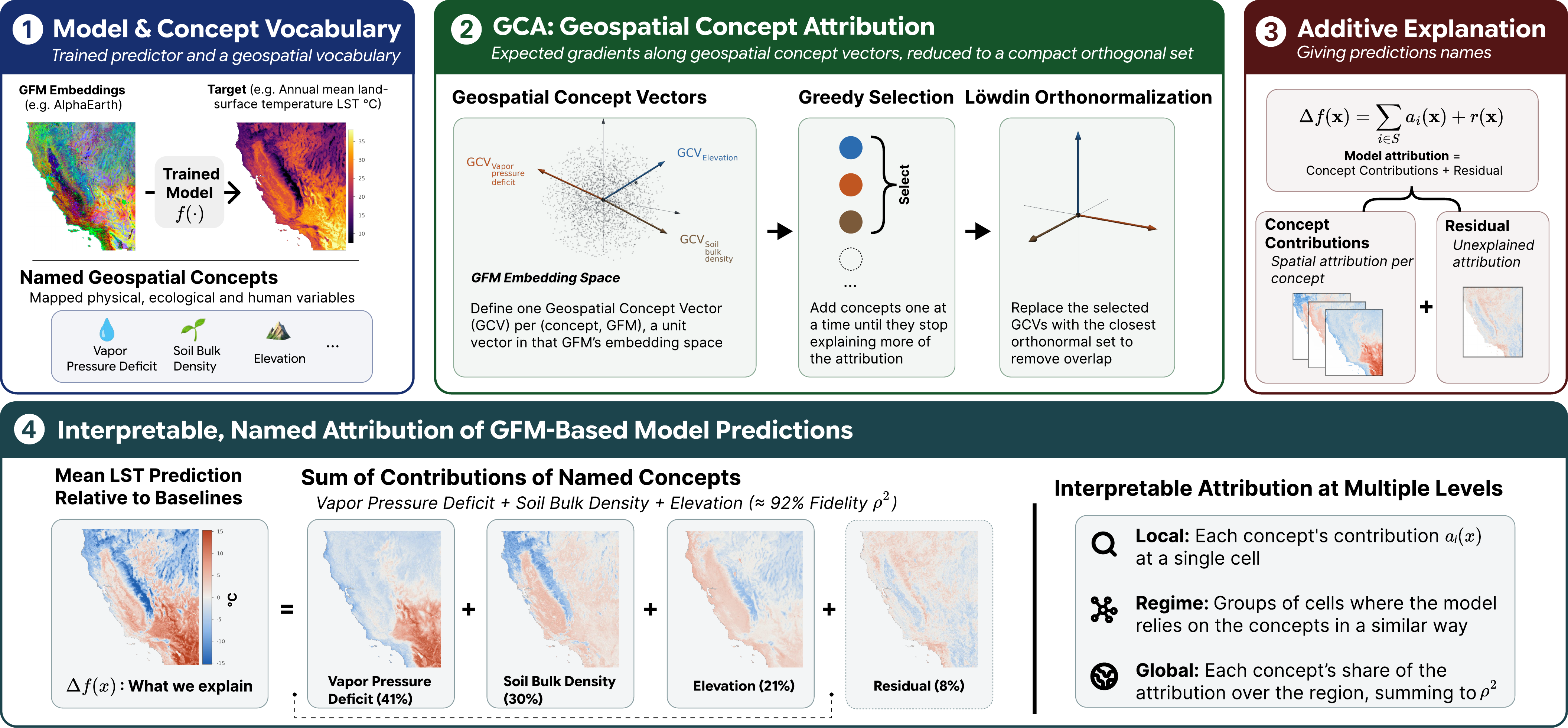}
  \end{center}
  \caption{GCA on one trained model, the annual mean of daytime land-surface
  temperature (MODIS) predicted from AlphaEarth embeddings over California.
  (1)~A downstream model maps the embedding of every cell to a prediction, and
  a vocabulary of named geospatial concepts is given. (2)~Each concept has a
  unit vector in the embedding space, fitted from a labeled covariate. Expected
  gradients give the model's attribution, concepts are added greedily until
  they stop explaining more of it, and the selected vectors are replaced by
  their L\"owdin orthonormalization. (3)~The attribution at every cell is the
  sum of one contribution per selected concept and an unexplained residual.
  (4)~The attribution of the example model, the contributions of its three
  concepts and the residual, centered over cells and on one color scale in
  degrees Celsius (red raises the prediction, blue lowers it). Percentages are
  shares, which sum to the fidelity $\rho^2=0.92$. The contributions give a
  local explanation at each cell, groups of cells with similar contributions
  give regimes, and the shares give the global explanation.}
  \label{fig:workflow}
\end{figure*}

\subsection{Preliminaries}
A location is represented by GFM embedding $\bm{x}\in\mathbb{R}^{n}$, and the
prediction we wish to explain is the scalar output $f:\mathbb{R}^{n}\to\mathbb{R}$ of a
trained downstream model. For a regressor $f$ is the predicted value. For a
binary classifier with logit $z(\bm{x})$ it is the predicted probability
$f(\bm{x}) = \sigma(z(\bm{x}))$, and a problem with several classes is treated
as one binary classifier per class. For a baseline $\bm{b}$ let
$\bm{u} = \bm{x}-\bm{b}$ and let
$\gbar = \int_0^1 \nabla f(\bm{b} + \alpha\bm{u})\,d\alpha$ be the path-averaged
gradient. Completeness \citep{sundararajan2017} gives
$f(\bm{x}) - f(\bm{b}) = \bm{u}\cdot\gbar$\inlineeq{eq:completeness}.
We use expected gradients \citep{erion2021}, in which $J$ baselines
$\bm{b}_1,\dots,\bm{b}_J$ are drawn uniformly from the data, independently of the
target, and one $\alpha\sim U(0,1)$ is drawn for each $(\bm{x},\bm{b}_j)$ pair.
The quantity explained is the change in prediction relative to the baselines,
$\dy(\bm{x}) = f(\bm{x}) - \frac{1}{J}\sum_j f(\bm{b}_j)$, which is the expectation over the path positions of
$\frac{1}{J}\sum_j \bm{u}_j\cdot\gbar_j$.

\paragraph{Problem statement.}
The attribution $\dy$ is complete but indexed by the unnamed coordinates of the
embedding. Despite a growing body of work on what these coordinates encode
\citep{benson2026geosae,betti2026earthembedding,rahman_physically_2026}, mapping
them one to one onto human-readable concepts remains a challenge.
Given a vocabulary of named directions in the embedding, we seek a small set
$S$ of them and a decomposition of $\dy$ that is computed from the trained
model's own attribution, that assigns no part of the attribution to two
concepts when their directions overlap, and that reports the residual the set
does not account for.

\subsection{Attribution along geospatial concept vectors (GCVs)}
\label{sec:attr}
A \emph{geospatial concept vector} $\bm{c}_i$ is a unit direction in
embedding space along which a labeled covariate can be read off linearly. Here, we
fit it by ridge regression of the covariate on the embeddings of the cells
where the covariate is known, similar to regression concept vectors in
\cite{graziani2018rcv}, and take the normalized weight vector,
$\bm{c}_i = \bm{w}_i/\|\bm{w}_i\|$.
The ridge penalty trades how precisely a vector reads its concept against how
much of the model the vocabulary explains. We describe and study the penalty $\lambda$ in Appendix~\ref{app:concepts}.
The pool of $P$ concept vectors is the \emph{vocabulary}. We define the contribution of
concept $i$ at location $\bm{x}$ as the attribution along its direction
\citep{schrouff2021best},
$a_i(\bm{x}) = \frac{1}{J}\sum_{j=1}^{J} (\bm{u}_j\cdot\bm{c}_i)\,(\gbar_j\cdot\bm{c}_i)$\inlineeq{eq:contrib}.

\paragraph{Decomposition along a set.}
We explain the model with a short set $S$ of concepts (Figure~\ref{fig:workflow}).
Concept vectors are often oblique, and the contributions of Equation~\eqref{eq:contrib}
summed over a set count the attribution along directions that the vectors share
more than once and that along other directions less than once
(Appendix~\ref{app:matrix}). We therefore read the attribution of a set along its symmetric
orthonormalization \citep{lowdin1950}. With $C_S$ the matrix of the set's
concept vectors and $G_S=C_S^{\!\top}C_S$, the directions
$Q_S = C_S\,G_S^{-1/2}$ are the orthonormal basis of the span of $S$ closest to
the concept vectors.
The contribution of concept $i$ in $S$ is Equation~\eqref{eq:contrib} with
$\bm{q}_i$ in place of $\bm{c}_i$, and
$\hat{s}_S(\bm{x}) = \sum_{i\in S} a_i(\bm{x}) = \frac{1}{J}\sum_{j=1}^{J} (P_S\bm{u}_j)\cdot\gbar_j \approx \dy(\bm{x})$\inlineeq{eq:approx},
where $P_S$ is the orthogonal projection onto the span of $S$.

\begin{proposition}[Additive decomposition]
\label{prop:decomp}
Let the concept vectors of $S$ be linearly independent. Then at every location
\begin{align*}
\sum_{i\in S} a_i(\bm{x}) &= \frac{1}{J}\sum_{j=1}^{J}(P_S\bm{u}_j)\cdot\gbar_j , \\
\dy(\bm{x}) - \hat{s}_S(\bm{x}) &= \frac{1}{J}\sum_{j=1}^{J}\bigl((I-P_S)\bm{u}_j\bigr)\cdot\gbar_j .
\end{align*}
\end{proposition}
We place the proof in Appendix~\ref{app:matrix}. Each displacement $\bm{u}_j$
splits into its part inside the span of $S$ and its part outside it. The
contributions add up exactly to the model's attribution of the first part, with
nothing counted twice. The remainder is the attribution of the second part,
which no concept in $S$ reaches. In practice $\gbar_j$ is estimated at one path
position, which adds a zero-mean error to the remainder. The selection admits
only a concept with a component outside the current span, so the condition of
the proposition always holds. We name each $\bm{q}_i$ after its concept, to
which it stays close (mean cosine $\bm{q}_i\cdot\bm{c}_i$ of $0.96$ over all
selected concepts, Appendix~\ref{app:matrix}).

\paragraph{Fidelity.}
We measure how much of the attribution a set explains by the centered $R^2$ over
cells,
$\rho^2(S) = 1 - \sum_{\bm{x}} \bigl(\widetilde{\dy}(\bm{x}) - \sum_{i\in S}\tilde{a}_i(\bm{x})\bigr)^2 \big/ \sum_{\bm{x}} \widetilde{\dy}(\bm{x})^2$\inlineeq{eq:rho2},
where a tilde denotes centering over cells. Centering removes each map's level,
which depends on the baseline sample rather than the target, so $\rho^2$ scores
spatial pattern. The \emph{share} of a selected concept is
$\mathrm{share}_i = \bigl(2\,\mathrm{Cov}(a_i,\dy) - \mathrm{Cov}(a_i,\hat{s}_S)\bigr)/\mathrm{Var}(\dy)$\inlineeq{eq:share}.
The shares of a set sum to $\rho^2(S)$ (Appendix~\ref{app:matrix}), so a
reported set reads as a budget made of the shares of its concepts and a
remainder $1-\rho^2$. A share can be negative. The contribution of that
concept then offsets part of the contributions of the others, and it raises
the fidelity as a correction to them. The contributions $a_i(\bm{x})$ are the local explanation
of the model and the shares its global explanation. The \emph{sign} we report
for a concept is that of the slope of $a_i(\bm{x})$ on the cell's position
along its direction, $(\bm{x}-\bar{\bm{x}})\cdot\bm{c}_i$. It is positive when
cells further along the concept receive a higher prediction.

\subsection{Greedy selection}
\label{sec:selection}
Concepts are added one at a time (Algorithm~\ref{alg:greedy} in Appendix~\ref{app:trace}). A candidate is
admissible under an angle condition, $|\bm{c}_i\cdot\bm{c}_k|\le 0.5$ for every
selected $k$, which in practice keeps each $\bm{q}_i$ close to its concept
vector (Appendix~\ref{app:matrix}). Adding
candidate $i$ extends the span by the unit vector $\bm{w}_i$ along the part of
$\bm{c}_i$ orthogonal to it. With $b_i$ the attribution along $\bm{w}_i$
(Equation~\eqref{eq:contrib} with $\bm{w}_i$ in place of $\bm{c}_i$, centered
over cells), the sum of the set becomes $\hat{s}_S+b_i$. The gain $g_i$ is the
fall in the squared residual, and divided by $\|\widetilde{\dy}\|^2$ it is exactly
$\rho^2(S\cup\{i\})-\rho^2(S)$. Selection stops when the best candidate would
add less than $\tau = 1\%$ of $\mathrm{Var}(\dy)$, so the set size is
determined by the data. A concept that is important on its own is not selected
if the concepts already in the set cover what it would add
(Appendix~\ref{app:trace} traces one selection). The greedy set is not guaranteed
to be the best of its size.

\subsection{Stability}
\label{sec:stability}
The contributions, and therefore the selected set, depend on the baseline
sample. We repeat the selection on $R=8$ independent draws of the $J$ baselines
and the path positions, and report the set from the first draw. We compare it
with each other draw by their \emph{share agreement}, the fraction of the
explanation's weight that the two have in common (Appendix~\ref{app:seeds}), and
call an explanation \emph{reproduced} when the agreement is at least $0.9$. The
model is fixed across the draws, so these figures measure whether the
explanation has converged in $J$ (Section~\ref{sec:stab}).

\subsection{Attribution regimes}
\label{sec:regimes}
A model's use of the concepts varies over space. Between the local
contributions and the global shares, we give a regional explanation by
clustering the cells on their contributions along the selected directions. We
call the clusters \emph{attribution regimes} and report, for each, the mean
contribution of every concept and the fidelity over its cells.

\section{Experiments}
\label{sec:results}
\subsection{Setup}
\label{sec:setup}

\paragraph{Regions.}
The study covers two regions on a $0.025^\circ$ grid, for the year $2023$. They
are the bounding box of California including parts of Nevada, excluding ocean ($124{,}968$ cells, of
which $53\%$ lie within the state), and Texas ($104{,}839$ cells within the
state). Every analysis is run separately in each region with the same settings.

\paragraph{Embeddings.}
We use five GFMs, namely AlphaEarth \citep{alphaearth} (Satellite Embedding
V1, $64$-d), TESSERA \citep{feng2026tessera} (v1.1, $128$-d), TerraMind
\citep{jakubik2025terramind} (v1 small, $384$-d), Prithvi
\citep{szwarcman2026prithvi} (Prithvi-EO-2.0 $100$M-TL, $768$-d) and Clay
\citep{clay2024} (v1.5, $1024$-d). AlphaEarth and TESSERA are distributed as
precomputed $10$\,m annual products, of which we use $2023$. For AlphaEarth we
read the pixel at the grid point, and for TESSERA we average a $10\times10$
lattice of pixels that spans the $1$\,km cell
(Appendix~\ref{app:concepts}). TerraMind, Prithvi
and Clay are run on Sentinel-2 imagery for June--August $2023$ through
\texttt{rs-embed} \citep{ye2026rsembed}.

\paragraph{Downstream models.}
Each target on each embedding has its own MLP ($n\to128\to64\to1$), trained
with squared error for regression and cross-entropy for classification. The
number of epochs is chosen by five-fold cross-validation over $0.5^\circ$
blocks to control for overfitting (Appendix~\ref{app:targets}). 
We then train each model over the whole domain with the chosen number of epochs
and apply GCA with $J=4096$ baselines (stability under $J$ in Section~\ref{sec:stab}).

\paragraph{Concept vocabulary.}
The vocabulary has $65$ concept vectors over California and $61$ over Texas,
fitted from public gridded covariates
of land cover, terrain, climate, soil and human footprint, in each embedding's
own space. The vocabulary of a region is the same for all five GFMs. A covariate
is a concept in a region only where the five GFMs encode it, with a mean
held-out $R^2$ above $0.5$, or a mean held-out AUC above $0.7$ for a class.
For each regression and classification target
we withhold every concept that
is the same quantity as the target, that is derived from it or from the same
source product, or whose rank correlation with it over the cells is at least
$0.9$, so that no target is trivially explained by a copy of itself. Appendix~\ref{app:concepts} gives the fitting
procedure and the quality of the vocabulary.

\paragraph{Targets.}
The $17$ regression targets are gridded quantities on which Earth-observation
embeddings have been evaluated in prior work \citep{alphaearth,rolf2021mosaiks,feng2026tessera,szwarcman2026prithvi,marsocci2024pangaea,rahman_physically_2026}.
They fall in six domains, which are vegetation ($5$),
climate and water ($4$), surface energy ($3$), human footprint ($2$), terrain
and hydrology ($2$) and soil ($1$). The $19$
binary classification targets of each region, also with precedent in earlier work, are land-cover classes
\citep[LCMAP,][]{brown2020lcmap}, vegetation types
\citep[LANDFIRE,][]{rollins2009landfire} and crop types on cropland cells
\citep[the Cropland Data Layer,][]{boryan2011cdl} (Appendix~\ref{app:targets}).
Each explanation describes one trained model. Where we name a GFM as the subject of a prediction or an explanation, we mean the model trained on it, and differences between GFMs are differences between these models.

\subsection{Main results}
\label{sec:main}

\begin{table}[t]
  \caption{Attribution along concept vectors on five GFMs at native width
  (medians, $J=4096$), over the models of the $17$ regression targets and the
  $19$ binary classifiers of each region. \emph{$n$}: embedding width. \emph{CV}: five-fold
  cross-validated $R^2$ (regression) or AUC (classification). \emph{$\rho^2$}: fidelity.
  \emph{Set}: number of concepts selected. Every entry is the median over the models.}
  \label{tab:main}
  \begin{center}
  \begin{small}
  \setlength{\tabcolsep}{4pt}
  \begin{tabular}{lrrrrrrr}
    \toprule
    & & \multicolumn{3}{c}{California} & \multicolumn{3}{c}{Texas} \\
    \cmidrule(lr){3-5}\cmidrule(lr){6-8}
    GFM & $n$ & CV & $\rho^2$ & Set & CV & $\rho^2$ & Set \\
    \midrule
    \multicolumn{8}{l}{\emph{Regression}} \\
    AlphaEarth & $64$   & $0.93$ & $0.93$ & $5$ & $0.92$ & $0.95$ & $4$ \\
    TESSERA    & $128$  & $0.93$ & $0.91$ & $5$ & $0.91$ & $0.92$ & $5$ \\
    TerraMind  & $384$  & $0.90$ & $0.87$ & $8$ & $0.91$ & $0.88$ & $8$ \\
    Prithvi    & $768$  & $0.90$ & $0.89$ & $4$ & $0.93$ & $0.90$ & $5$ \\
    Clay       & $1024$ & $0.89$ & $0.78$ & $7$ & $0.89$ & $0.86$ & $6$ \\
    \midrule
    \multicolumn{8}{l}{\emph{Classification}} \\
    AlphaEarth & $64$   & $0.97$ & $0.88$ & $7$ & $0.96$ & $0.88$ & $8$ \\
    TESSERA    & $128$  & $0.97$ & $0.82$ & $8$ & $0.96$ & $0.87$ & $8$ \\
    TerraMind  & $384$  & $0.97$ & $0.81$ & $9$ & $0.97$ & $0.81$ & $9$ \\
    Prithvi    & $768$  & $0.97$ & $0.76$ & $8$ & $0.97$ & $0.85$ & $8$ \\
    Clay       & $1024$ & $0.96$ & $0.71$ & $8$ & $0.96$ & $0.77$ & $8$ \\
    \bottomrule
  \end{tabular}
  \end{small}
  \end{center}
\end{table}

Over the $17$ regression targets, a median of four to eight concepts explains
$0.78$--$0.93$ of the attribution variance over California and $0.86$--$0.95$
over Texas (Table~\ref{tab:main}, with the distribution of set sizes in
Appendix~\ref{app:stab}). All $85$ California models and all but three of the
$85$ Texas models have a fidelity above $0.5$, and fidelity is within $0.08$
between the regions on every GFM. Fidelity is loosely related to
out-of-sample accuracy (Appendix~\ref{app:fidacc}).
The $19$ binary classifiers of each region are explained somewhat less well,
with seven to nine concepts and a fidelity of $0.71$--$0.88$ (Appendix~\ref{app:cls}).

\subsection{Stability}
\label{sec:stab}
With the model fixed, the fraction of redraws that reproduce the reported
explanation, over the $17$ regression models of a GFM, rises with $J$, from $81$--$92\%$ at $J=256$ to $95$--$100\%$ at
$J=4096$ over California and from $80$--$94\%$ to $91$--$100\%$ over Texas, and
the mean agreement rises from $0.90$--$0.97$ to $0.97$ or more
(Appendix~\ref{app:seeds}, with the classifiers). The disagreement is therefore sampling noise in the
attribution, which $J$ controls. At $J=4096$ the leading concept is selected in
every draw for every regression model over Texas and for all but one over California.

\paragraph{Sensitivity to the concept vectors.}
The explanation depends more on how the concept vectors are fitted than on the baselines (Appendix~\ref{app:concepts}). When the vectors are refitted on a bootstrap resample of the cells, the leading concept stays the same or a closely related one on $98$--$100\%$ of the regression models and $89$--$92\%$ of the classifiers. When the ridge penalty is changed tenfold, it does so on $79$--$92\%$ and $61$--$77\%$, and the minor concepts and the shares move. The leading concept is the most stable part of an explanation, and the minor concepts and exact shares are relative to the fitted vocabulary.

\subsection{Validity of shares and names}
\label{sec:validity}

\begin{table}[t]
  \caption{Deletion test, medians over the regression models of a GFM, averaged over the
  five GFMs. \emph{Set deleted}: change in the predictions, as a fraction of
  their variance, when the selected set or a random set of the same size is
  deleted. \emph{Rank corr.}: rank correlation between the change when each
  concept is deleted on its own and its GCA or probing score.
  Appendix~\ref{app:validity} gives each GFM and the classifiers.}
  \label{tab:deletion}
  \begin{center}
  \begin{small}
  \setlength{\tabcolsep}{3.5pt}
  \begin{tabular}{lrrrr}
    \toprule
    & \multicolumn{2}{c}{Set deleted} & \multicolumn{2}{c}{Rank corr.} \\
    \cmidrule(lr){2-3}\cmidrule(lr){4-5}
    Region & GCA  & Random & GCA & Probing \\
    \midrule
    California & $0.85$ & $0.28$ & $0.86$ & $0.63$ \\
    Texas      & $0.84$ & $0.19$ & $0.85$ & $0.62$ \\
    \bottomrule
  \end{tabular}
  \end{small}
  \end{center}
\end{table}

\paragraph{Deletion.}
To delete a concept, we remove its direction from every embedding and run the
trained model again, without retraining (Appendix~\ref{app:validity}). Deleting
the whole selected set changes the predictions by a median $0.65$--$0.97$ of
their variance, against $0.14$--$0.39$ for as many randomly chosen concepts
(Table~\ref{tab:deletion}, and per GFM in Appendix~\ref{app:validity}). The model
depends on the concepts GCA names far more than on others.

We also delete each concept that is not withheld on its own and rank the
concepts by the change. The \emph{GCA score} of a concept,
$|\mathrm{Cov}(a_i,\dy)|/\mathrm{Var}(\dy)$\inlineeq{eq:gcascore}, is defined
whether or not the concept was selected. The \emph{probing} score,
$\mathrm{corr}(\bm{x}\cdot\bm{c}_i, y)^2$, does not use the trained model, so
it measures \emph{what} the embedding encodes and not \emph{how} the model uses
it. The GCA score agrees with deletion at a median rank correlation of
$0.81$--$0.89$ and probing at $0.45$--$0.72$, and
the classifiers show the same pattern (Appendix~\ref{app:validity}).
Sensitivity along the concept vector, the quantity of TCAV \citep{kim2018tcav}, ranks single concepts about as
well ($0.80$--$0.91$, Appendix~\ref{app:validity}), but its scores do not sum to the prediction and count what
overlapping concepts share more than once. What GCA adds is the additive budget of contributions and the reported remainder.

\paragraph{Perturbation.}
\label{sec:perturb}
Deletion ranks the concepts of a model. Here, instead, the perturbation test checks the size
of each contribution cell by cell. For a selected concept we replace the
coordinate of the embedding along its direction $\bm{q}_i$ by that of a
baseline, leave every other coordinate unchanged, and record the change in the
prediction, averaged over baselines (Appendix~\ref{app:validity}). We
score their agreement by an $R^2$ with both maps centered over the cells, pooled over
the cells and the selected concepts of a model, which is $1$ when the measured
change equals the contribution at every cell for every concept. The median
over the regression models of a GFM is $0.88$--$0.97$, and the measured change
and the contribution are correlated at $0.92$--$0.97$. The agreement is below
$0.7$ on $3$ of the $170$ models and below $0.5$ on none. The contributions therefore
state by how much the prediction moves when a concept is changed, in addition
to which concepts matter. The agreement is lower on the classifiers, which are
explained through the predicted probability. Its median over the classifiers of a
GFM is $0.63$--$0.77$, and it is below $0.5$ on $17$ of the $190$ classifiers
(Appendix~\ref{sec:baselines}). We use the same test to compare with other methods
in Section~\ref{sec:compare}.

\paragraph{Recovery of planted concepts.}
\label{sec:recovery}
To test the names we explain models of $40$ synthetic targets per region, each a
weighted sum of two to five standardized covariates from the vocabulary
(Appendix~\ref{app:validity}). Over California the selected sets recover a median
$75$--$93\%$ of the planted composition by weight, against $33$--$37\%$ for
random sets of the same size, and over Texas $77$--$97\%$. The selection names $49$--$78\%$ of the planted
concepts exactly. GCA therefore identifies the family of variables behind a
prediction and their approximate weights, and not always the exact variable
among correlated ones.

\subsection{Comparison with other methods}
\label{sec:compare}

We compare with three other accounts of the same models, a concept bottleneck
fitted to the model's output, an unnamed dictionary learned from the
embeddings, and unnamed directions in place of the vocabulary.

\paragraph{Post-hoc concept bottleneck model.}
A post-hoc concept bottleneck model (PCBM) \citep{yuksekgonul2023pcbm} fits a
sparse linear model on the concept scores. We fit it to the network's output
with the number of concepts GCA selects. Its median fidelity is lower than ours
on AlphaEarth, TESSERA and Prithvi in both regions ($0.81$--$0.86$ against
$0.89$--$0.95$) and about equal or higher on TerraMind and Clay over California. In the
perturbation test of Section~\ref{sec:validity} its terms agree with the measured
change at a median of $0.32$ to $0.78$ per GFM, against $0.88$--$0.97$ for our
contributions, and ours is higher on every model (Appendix~\ref{sec:baselines}).
A PCBM describes a surrogate fitted to the output, whereas a GCA contribution
is read from the model's own gradients, which is why it tracks what the model
does under perturbation.

\paragraph{Sparse-autoencoder dictionary.}
A sparse autoencoder (SAE) writes an embedding as a sparse combination of
unnamed features plus a reconstruction error \citep{benson2026geosae}. We
explain the AlphaEarth and TESSERA models through dictionaries of $1024$
features with the same selection (Appendix~\ref{app:sae}). Their terms agree with
the perturbation test nearly as well as ours ($0.85$--$0.92$ against
$0.90$--$0.97$), but the account is diffuse. The selected set has $13$--$17$
features where ours has $4$--$5$ concepts, at a fidelity lower by
$0.04$--$0.11$, and features that match nothing in our
vocabulary hold $9$--$16\%$ of an explanation. A GCA explanation is about three
times shorter and every term has a name, whereas SAE features have to be matched
to reference concepts after the fact, which their authors find possible for a
minority of a dictionary's features \citep{benson2026geosae}.

\paragraph{Unnamed directions.}
We also replace the vocabulary by directions without names, selected the same
way at the same set size. The centered embeddings of random cells explain about
as much as named concepts (within $0.08$ on every GFM), and random directions
far less ($0.10$--$0.66$, Appendix~\ref{sec:baselines}). The names therefore
come at little or no cost in coverage.

\subsection{Case study: Land-surface Temperature}
\label{sec:example}

\begin{figure}[t]
  \begin{center}
  \includegraphics[width=\columnwidth]{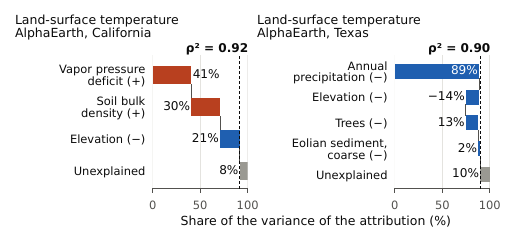}
  \end{center}
  \caption{Global explanations of two models, the annual mean of daytime
  land-surface temperature on AlphaEarth over California (left) and over Texas
  (right). The bars are the shares of the selected concepts, stacked from zero,
  and they end at the fidelity $\rho^2$. The gray bar is the unexplained part.
  A negative share runs backward. Red $(+)$ marks a concept that raises the
  prediction as it increases and blue $(-)$ one that lowers it
  (Section~\ref{sec:attr}).}
  \label{fig:shares}
\end{figure}

Figure~\ref{fig:workflow} (panel 4) shows the explanation of the annual mean of daytime
land-surface temperature
(MODIS) on AlphaEarth over California. Three concepts explain $92\%$ of the
attribution (Figure~\ref{fig:shares}, left). Vapor pressure deficit ($41\%$) raises the
prediction over the south-eastern deserts, soil bulk density ($30\%$) lowers it
where the soil is light, over the north coast and the Sierra Nevada, and elevation
($21\%$) raises it over the Central Valley and lowers it over the mountains.
The models differ in the
concept that leads. Vapor pressure deficit leads on AlphaEarth and Prithvi ($41$--$48\%$) and mean air temperature on TESSERA,
TerraMind and Clay ($37$--$65\%$). 

\paragraph{Differences between the regions.}
\label{sec:texas}
At similar fidelity, the explanations of the two regions can differ. The
AlphaEarth model of the same target over Texas is about as accurate
(cross-validated $R^2$ of $0.94$ against $0.96$). There, annual precipitation
alone holds $89\%$ and lowers the prediction (Figure~\ref{fig:shares}, right),
and elevation, with a share of $-14\%$, offsets part of it over the high, dry
west. Appendices~\ref{app:relet} and~\ref{app:wildfire} give further examples.

Two further readings of this case are in the appendix. Fidelity is uneven
over space, from $0.64$ over the Central Valley and the coastal lowlands to
$0.95$ over the south-eastern deserts (Appendix~\ref{app:lstregimes}). A
faithful and stable explanation can also name a concept with no physical
bearing on the target (Appendix~\ref{app:names}). A name states
which labeled direction the model follows, not a physical mechanism.

\begin{figure}[t]
  \begin{center}
  \includegraphics[width=\columnwidth]{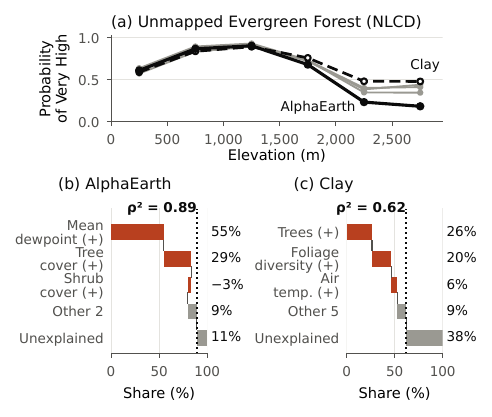}
  \end{center}
  \caption{Five classifiers of California's CALFIRE ``Very High'' fire hazard zone, trained
  on the land the state has mapped and applied to unmapped Evergreen Forest (NLCD).
  (a) Mean predicted probability by elevation. (b), (c) Explanations of AlphaEarth and Clay over the forest cells, with shares that sum to the fidelity $\rho^2$.
  The sign after a concept is the direction of its contribution.}
  \label{fig:fhszmain}
\end{figure}

\subsection{Testing domain transfers}
\label{sec:transfer}
GFMs are increasingly used to extend predictions from labeled areas to regions without labels, such as wildfire hazard ratings and susceptibility maps
\citep{alphaearth,houriez2025scalable,johnson2025lfmc,zhuang2026aefwildfire}.
Accuracy on labeled land may not transfer to new terrain \citep{meyer2021,stark2026transfer}, and without ground truth the transfer is difficult to evaluate. We examine two cases,
a transfer to unlabeled land within a region and a transfer between regions.

\begin{figure}[t]
  \begin{center}
  \includegraphics[width=\columnwidth]{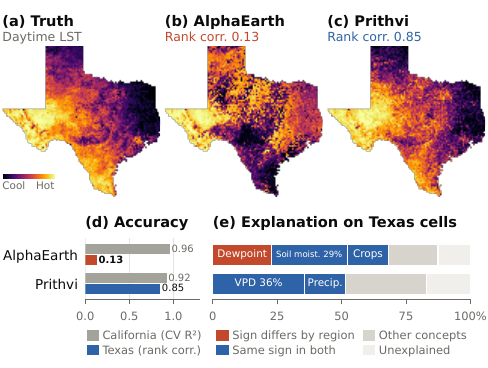}
  \end{center}
  \caption{Land-surface temperature (LST) models trained in California and applied to Texas.
  (a) Texas truth. (b), (c) Predictions of the AlphaEarth and Prithvi models, each shown as a percentile within Texas.
  (d) Cross-validated $R^2$ in California and rank correlation with the truth in Texas.
  (e) Explanation of the two California models on the Texas cells, computed without Texas labels. Segments are shares of the
  variance of the prediction. VPD is vapor pressure deficit, Precip. is wettest-month precipitation ($16\%$), and Crops holds $16\%$.
  Red marks a concept whose rank correlation with the target changes sign between the regions, which is computed from the Texas truth.}
  \label{fig:lsttransfer}
\end{figure}

\paragraph{\textit{Land-surface temperature across regions.}}
We apply the California models of
land-surface temperature on AlphaEarth and Prithvi to Texas without retraining (Figure~\ref{fig:lsttransfer}).
AlphaEarth is the more accurate model in California (cross-validated $R^2$ of $0.96$ against $0.92$), but its Texas
predictions have a rank correlation of only $0.13$ with the truth. The Prithvi model reaches $0.85$. Here, we apply rank correlation to not penalize the model on absolute range of output values and to emphasize relative difference between locations.

The explanations of the two models differ, and computing them needs no Texas labels. We explain each California model on the Texas cells with the
Texas concept vectors ($\rho^2$ of $0.88$ and $0.83$). The AlphaEarth model's explanation rests on top-layer soil moisture ($29\%$),
mean dewpoint ($23\%$) and cropland ($16\%$).
The Prithvi model's is led by vapor pressure deficit ($36\%$) and wettest-month precipitation ($16\%$)
(Figure~\ref{fig:lsttransfer}e).

Whether a named concept relates to the target in the new region as it does in the training region is a judgment the user makes from domain knowledge. Here we can check it against the Texas truth. The Prithvi model's concepts keep their relation to land-surface temperature in both regions (rank correlations of
$+0.88$ and $+0.81$ for vapor pressure deficit and $-0.43$ and $-0.71$ for wettest-month precipitation), as does soil
moisture, the largest concept of the AlphaEarth model ($-0.69$ and $-0.58$). Mean dewpoint does not. It rises with
temperature in California ($+0.41$) and falls with it in Texas ($-0.26$), so part of what the AlphaEarth model follows
is a relationship that holds only where it was trained.

These two models are the best and the worst of the five transfers, and the check does not account for every weaker one. The Clay model reaches only $0.50$ although its two leading concepts on the Texas cells keep their sign. An explanation on unlabeled cells is therefore not a complete test of transfer, but it allows those with domain knowledge to question the model and reason about why results can diverge.

\paragraph{\textit{Wildfire hazard on unmapped land.}}
California's CALFIRE Fire Hazard Severity Zone (FHSZ) \texttt{Very High} designation carries regulatory consequences, including building standards and disclosure at property sales. However,
the State Responsibility Area (SRA) map does not cover all of the study region. To examine domain transfer, we train five classifiers of
the \texttt{Very High} zone, one per GFM, on the mapped land (cross-validated AUC
$0.92$--$0.93$) and apply them to the unmapped land in the study region. On Evergreen Forest (NLCD) locations, the models
agree to within $0.06$ up to an elevation of $1{,}500$\,m and split above $2{,}000$\,m, where the AlphaEarth model would
designate $20\%$ of the forest and the Clay model $47\%$
(Figure~\ref{fig:fhszmain}). 
Accuracy on the mapped land provides little basis for why the predictions of the five models diverge. GCA, however, reveals what drives their predictions.
Mean dewpoint is the leading concept for the AlphaEarth model ($55\%$), and in this region dewpoint closely tracks elevation. For the Clay model, the leading concepts are the tree class of Dynamic World ($26\%$) and foliage height diversity ($20\%$), which do not follow the same elevation gradient. This suggests that the AlphaEarth model predictions decrease in response to lower dewpoint, and by association elevation, whereas the Clay model is largely insensitive to dewpoint. The explanations do not establish which model is correct. Rather, they turn an otherwise unexplained disagreement into a question the downstream user can evaluate before trusting either map (Appendix~\ref{app:fhsz}).

\section{Conclusion}
\label{sec:conclusion}
Geospatial Concept Attribution (GCA) decomposes the attributions of downstream models built on geospatial foundation model (GFM) embeddings into contributions from named geospatial concepts. Across five GFMs and two regions, a median of four to eight concepts explains 78–95\% of attribution variance for regression models, with contributions summing exactly to the attribution within their span and the unexplained remainder reported.  Future work could use GCA to diagnose why models diverge, as in
the wildfire case. GCA may also be used to correct a model when the correct response is known, for example by discouraging reliance on a concept that stands in for the intended one. GCA could also be used to compare downstream models built on different GFMs by what they rely on, not only by how accurate they are. In all, by making downstream model reliance readable in terms of named geospatial properties, GCA gives researchers and downstream users a basis for exercising informed judgment about when and how to trust predictions, and for communicating the basis of that trust to the broader public.

\section*{AI Use Statement}
An AI coding assistant (Claude, Anthropic) was used to assist in running the
analysis code, to carry out experiments specified by the author, 
and edit text. The author designed the study, chose the methods and
experiments, checked the results against the stored outputs, and is
responsible for the content of the paper.

\section*{Impact Statement}
This paper presents a method for explaining models built on geospatial foundation model embeddings. Such models are increasingly used to inform consequential decisions about land management, agriculture, and hazard mitigation and have demonstrated strong performance across a wide range of tasks. By expressing a model's attribution in named geospatial concepts, our method helps practitioners inspect which properties of the Earth's surface a model relies on when making predictions. This can support more informed judgments about when to trust, question, or seek further validation of model predictions, and help communicate the basis for these judgments to decision-makers and the broader public.

\bibliography{refs}
\bibliographystyle{icml2027}

\newpage
\appendix
\onecolumn
\section{Shares, fidelity and exactness}
\label{app:matrix}
With $\hat{s}_S=\sum_{i\in S}a_i$ the sum of the selected contributions,
Equation~\eqref{eq:rho2} expands to
\begin{equation}
\rho^2(S) \;=\; \frac{2\,\mathrm{Cov}(\hat{s}_S,\dy) - \mathrm{Var}(\hat{s}_S)}{\mathrm{Var}(\dy)}
\;=\; \sum_{i\in S}\frac{2\,\mathrm{Cov}(a_i,\dy) - \mathrm{Cov}(a_i,\hat{s}_S)}{\mathrm{Var}(\dy)} ,
\end{equation}
and the terms of the last sum are the shares of Equation~\eqref{eq:share}. A
share does not depend on the order of selection, but it does depend on the
other concepts of the set. It is negative when the concept's map offsets the
rest of the set by more than it adds, which is rare ($17$ of $493$ shares over
California and $23$ of $476$ over Texas). The most negative is $-0.14$, that of
elevation in the land-surface temperature model on AlphaEarth over Texas
(Section~\ref{sec:texas}).

\paragraph{Exactness.}
Summed over a set of unit directions $\bm{d}_i$, Equation~\eqref{eq:contrib} gives
$\frac1J\sum_j \bm{u}_j^{\!\top} M\, \gbar_j$ with $M=\sum_{i\in S}\bm{d}_i\bm{d}_i^{\!\top}$.
For the concept vectors themselves $M=C_SC_S^{\!\top}$, whose nonzero eigenvalues
are those of $G_S$. They differ from one when the vectors are oblique, and the
sum then counts attribution along shared directions more than once (eigenvalues
above one) or less (below one). Over the $170$ regression models of both
regions, $\|G_S-I\|_2$ has a median of $0.74$ and a maximum of $1.58$. For the directions $Q_S$,
$M=Q_SQ_S^{\!\top}=P_S$, so the contributions add up to the attribution of the
displacement within the span, without overlap and without loss.
\begin{proof}[Proof of Proposition~\ref{prop:decomp}]
$Q_S^{\!\top}Q_S = G_S^{-1/2}C_S^{\!\top}C_SG_S^{-1/2}=I$, and $Q_S$ has the
column space of $C_S$, so $Q_SQ_S^{\!\top}=P_S$. Summing
Equation~\eqref{eq:contrib} over the $\bm{q}_i$ gives
$\frac1J\sum_j\bm{u}_j^{\!\top}Q_SQ_S^{\!\top}\gbar_j$, which is the first identity.
The second follows from $\bm{u}_j=P_S\bm{u}_j+(I-P_S)\bm{u}_j$ and
Equation~\eqref{eq:completeness}.
\end{proof}
$Q_S$ is the
unique orthonormal basis of the span that minimizes $\sum_i\|\bm{q}_i-\bm{c}_i\|^2$
\citep{lowdin1950}, and $\bm{q}_i\cdot\bm{c}_i$ is the $i$th diagonal entry of
$G_S^{1/2}$. Over the $2{,}499$ concepts selected for the $360$ reported regression and
classification models of both regions, its mean is $0.96$ and its minimum
$0.86$, so each direction stays close to its concept vector.

No set of fewer than $n$ directions is exact for every model, since that
requires $P_S=I$, so the method reports the remainder.

\paragraph{Computation.}
For every cell we store the matrix
$T(\bm{x})=\frac1J\sum_j C^{\!\top}\bm{u}_j\,\gbar_j^{\!\top}C$ over the
vocabulary $C$ (symmetrized), on the same random path points as
Equation~\eqref{eq:contrib}. The contribution along any direction $C\bm{\alpha}$
is $\bm{\alpha}^{\!\top}T(\bm{x})\bm{\alpha}$, so the gain of every candidate at
every step of Algorithm~\ref{alg:greedy}, and the contributions along $Q_S$, are
computed from $T$ without further passes through the model.

\section{Selection algorithm}
\label{app:trace}

\begin{algorithm}[h]
  \caption{Greedy selection of concept vectors}
  \label{alg:greedy}
  \small
  \begin{algorithmic}
    \STATE {\bfseries Input:} attribution $\dy(\bm{x})$ with displacements $\bm{u}_j$ and gradients $\gbar_j$ at every cell $\bm{x}$, unit concept vectors $\bm{c}_1,\dots,\bm{c}_P$, threshold $\tau$
    \STATE $S \leftarrow \emptyset$, \ $r \leftarrow \widetilde{\dy}$ \hfill \COMMENT{residual, a map over cells}
    \LOOP
    \STATE $A \leftarrow \{i\notin S : |\bm{c}_i\cdot\bm{c}_k|\le 0.5\ \ \forall k\in S,\ (I-P_S)\bm{c}_i\neq\bm{0}\}$
    \STATE {\bfseries if} $A=\emptyset$ {\bfseries break}
    \FOR{$i\in A$}
    \STATE $\bm{w}_i \leftarrow (I-P_S)\bm{c}_i\,/\,\|(I-P_S)\bm{c}_i\|$ \hfill \COMMENT{part of $\bm{c}_i$ outside the span}
    \STATE $b_i(\bm{x}) \leftarrow \frac{1}{J}\sum_{j}(\bm{u}_j\cdot\bm{w}_i)(\gbar_j\cdot\bm{w}_i)$ \hfill \COMMENT{attribution along $\bm{w}_i$}
    \STATE $b_i \leftarrow \tilde{b}_i$ \hfill \COMMENT{minus its mean over cells}
    \STATE $g_i \leftarrow 2\sum_{\bm{x}} r(\bm{x})\,b_i(\bm{x}) - \sum_{\bm{x}} b_i(\bm{x})^2$ \hfill \COMMENT{fall in $\|r\|^2$}
    \ENDFOR
    \STATE $i^\star \leftarrow \arg\max_{i\in A} g_i$
    \STATE {\bfseries if} $g_{i^\star} < \tau\sum_{\bm{x}}\widetilde{\dy}(\bm{x})^2$ {\bfseries break}
    \STATE $S \leftarrow S\cup\{i^\star\}$, \ $r \leftarrow r - b_{i^\star}$
    \ENDLOOP
    \STATE {\bfseries Output:} $S$ and its contributions $a_i(\bm{x})$, Equation~\eqref{eq:contrib} along the columns $\bm{q}_i$ of $Q_S=C_S\,G_S^{-1/2}$
  \end{algorithmic}
\end{algorithm}

\section{Concept vocabulary}
\label{app:concepts}
The vocabulary is built from $55$ candidate covariates.
$50$ are continuous and their concept vectors are scored by
$R^2$. The other five are categorical products (lithology, landform, soil
texture, and the ESA and NLCD land cover maps) whose classes are scored by AUC.
Every class of a categorical product that covers at least $5\%$ of the cells
of a region is a binary concept in that region, and its concept vector is fitted to the indicator of that
class. This gives $22$ classes over California and $23$ over Texas, so $72$
candidate concepts over California and $73$ over Texas.

A covariate that the embeddings encode poorly cannot be named reliably. A
region's vocabulary therefore keeps a continuous covariate only where its
held-out $R^2$, averaged over the five GFMs, exceeds $0.5$, and a class only
where its mean held-out AUC exceeds $0.7$ (Table~\ref{tab:conceptfit}). The
rule is applied in each region and gives the same vocabulary to all five GFMs.
Seven covariates are left out in both regions (topographic position index, flow
accumulation, topographic wetness index, wind speed, distance to the nearest
road, growth in built surface and flooded vegetation), and five more over Texas
(snow cover, soil water content, built surface, the NO$_2$ column and the
valley landform). 

The resultant vocabulary has $65$ concepts over California ($43$
continuous and $22$ classes) and $61$ over Texas ($39$ and $22$).
Table~\ref{tab:concepts} lists the concepts of each vocabulary and the products they are taken
from. Time-varying products are summarized over $2023$, and products of a single epoch
keep the year given in the table. Every concept and target is read through Google Earth
Engine at the grid point at scale of $1$\,km.
The exception is GEDI, whose footprints sample only a small part of each cell.
Its three concepts are the mean of the quality-screened footprints that fall in
the cell between April $2019$ and December $2023$, which gives a value for
$96\%$ of the cells in California and $99\%$ in Texas.
Tables~\ref{tab:sources_conceptsa}--\ref{tab:sources_targets} give the asset,
band and reduction of every concept and target.

\paragraph{Footprint of the embeddings.}
The AlphaEarth embedding of a cell is read in the same way, at the grid point.
The TESSERA embedding of a cell is the mean of a $10\times10$ lattice of its
$10$\,m pixels, spaced $100$\,m apart over the $1$\,km cell, which has data for
$124{,}641$ of the $124{,}968$ California cells and for every Texas cell.
 TerraMind, Prithvi and Clay embed a Sentinel-2 chip centered on the grid point.

\begin{table}[p]
  \caption{The concepts of the vocabulary and their sources, with the number in California (CA, $65$ in all)
  and in Texas (TX, $61$). $^{c}$: in the California vocabulary only. $^{t}$: in the Texas vocabulary only.
  A class is in one vocabulary only where it covers less than $5\%$ of the other region's cells, and any other
  concept where the embeddings encode it too weakly there (Table~\ref{tab:conceptfit}). Binary
  concepts are single classes of a categorical product. All products were read
  through Google Earth Engine.}
  \label{tab:concepts}
  \begin{center}
  \begin{footnotesize}
\begin{adjustbox}{max width=\linewidth}
  \begin{tabular}{p{1.9cm}p{3.7cm}p{9.0cm}rr}
    \toprule
    Group & Source & Concepts & CA & TX \\
    \midrule
    Terrain & SRTM \citep{farr2007srtm} & Elevation, slope & $2$ & $2$ \\
            & ERGo (Conservation Science Partners) \citep{theobald2015ergo} & Landform classes: upper slope (warm, flat), lower slope (warm, flat); upper slope (normal)$^{c}$, lower slope (normal)$^{c}$, valley$^{c}$ & $7$ & $4$ \\
    Geology and soil & ERGo lithology \citep{theobald2015ergo} & Carbonate, non-carbonate, fine alluvial and coastal sediment; silicic residual$^{c}$, saline lake sediment$^{c}$; colluvial sediment$^{t}$, coarse eolian sediment$^{t}$ & $5$ & $5$ \\
            & OpenLandMap \citep{hengl2018olmclay,hengl2018olmsoc,hengl2018olmph,hengl2019olmwater,hengl2018olmbulk,hengl2018olmtexture} & Clay fraction, organic carbon, pH, bulk density; water content at $33$\,kPa$^{c}$; texture classes loam and sandy loam; clay loam$^{t}$, sandy clay loam$^{t}$ & $7$ & $8$ \\
    Vegetation & MODIS (MOD13A2, MOD15A2H) \citep{huete2002mod13,myneni2002mod15} & Mean NDVI, peak NDVI, mean EVI, mean leaf area index & $4$ & $4$ \\
            & Hansen Global Forest Change \citep{hansen2013gfc} & Tree cover in $2000$ & $1$ & $1$ \\
            & ETH Global Canopy Height $2020$ \citep{lang2023canopy} & Canopy height & $1$ & $1$ \\
            & GEDI L2B \citep{dubayah2020gedi} & Canopy cover, plant area index, foliage height diversity ($2019$--$2023$) & $3$ & $3$ \\
    Land cover & Dynamic World \citep{brown2022dynamicworld} & Mean class probability: water, trees, grass, crops, shrub and scrub, built, bare, snow and ice & $8$ & $8$ \\
            & ESA WorldCover $2021$ \citep{zanaga2022worldcover} & Tree cover, shrubland, grassland; bare or sparse vegetation$^{c}$; cropland$^{t}$ & $4$ & $4$ \\
            & NLCD $2021$ \citep{homer2020nlcd} & Evergreen forest, shrub and scrub, grassland, cultivated crops; pasture and hay$^{t}$; impervious surface & $5$ & $6$ \\
    Climate and water & PRISM \citep{daly2008prism} & Annual precipitation, wettest-month precipitation, mean air temperature, mean dewpoint & $4$ & $4$ \\
            & gridMET \citep{abatzoglou2013gridmet} & Vapor pressure deficit, downward solar radiation & $2$ & $2$ \\
            & ERA5-Land \citep{munozsabater2021era5land} & Soil moisture (top layer), surface runoff, evapotranspiration & $3$ & $3$ \\
    Surface energy, snow & MODIS (MOD11A2, MCD43A3, MOD10A1) \citep{wan2014mod11,schaaf2002mcd43,hall2002mod10} & Daytime and night-time land-surface temperature, white-sky shortwave albedo; snow cover$^{c}$ & $4$ & $3$ \\
    Human footprint & GHSL \citep{pesaresi2023ghsbuilts} & Built surface in $2020$$^{c}$ & $1$ & $0$ \\
            & GPW v4.11 \citep{ciesin2018gpw} & Population density in $2020$ & $1$ & $1$ \\
            & VIIRS day/night band \citep{elvidge2017viirs} & Night lights & $1$ & $1$ \\
            & Malaria Atlas Project \citep{weiss2018traveltime} & Travel time to the nearest city ($2015$) & $1$ & $1$ \\
            & Sentinel-5P \citep{veefkind2012tropomi} & Tropospheric NO$_2$ column$^{c}$ & $1$ & $0$ \\
    \bottomrule
  \end{tabular}
  \end{adjustbox}
  \end{footnotesize}
  \end{center}
\end{table}

\begin{table*}[p]
  \caption{Held-out fit of every candidate concept, averaged over the five GFMs, over California (CA) and Texas (TX).
  The concept vector is fitted on four folds of $0.5^\circ$ blocks and scored on the fifth, by $R^2$ for a continuous
  covariate (top) and by AUC for a class (bottom). A dagger marks a concept that is left out of that region's
  vocabulary (mean $R^2$ of $0.5$ or less, or mean AUC of $0.7$ or less), and a dash a class that covers less than
  $5\%$ of the region's cells.}
  \label{tab:conceptfit}
  \begin{center}
  \begin{footnotesize}
  \setlength{\tabcolsep}{3pt}
  \begin{adjustbox}{max width=\textwidth}
  \begin{tabular}{lrr@{\hskip 14pt}lrr}
    \toprule
    Continuous concept & CA & TX & Continuous concept & CA & TX \\
    \midrule
    Annual evapotranspiration (ERA5) & $0.77$ & $0.91$ & Mean wind speed (GRIDMET) & $0.32^\dagger$ & $0.27^\dagger$ \\
    Annual precipitation (PRISM) & $0.83$ & $0.90$ & Night-time land-surface temperature (MODIS) & $0.90$ & $0.86$ \\
    Annual surface runoff (ERA5) & $0.73$ & $0.76$ & Night-time lights (VIIRS) & $0.83$ & $0.58$ \\
    Bare ground (Dynamic World) & $0.93$ & $0.87$ & Peak NDVI greenness (MODIS) & $0.92$ & $0.90$ \\
    Built surface area (GHSL) & $0.67$ & $0.45^\dagger$ & Plant area index (GEDI) & $0.91$ & $0.80$ \\
    Built-surface growth since 2000 (GHSL) & $0.09^\dagger$ & $0.08^\dagger$ & Population density (GPW) & $0.77$ & $0.68$ \\
    Built-up (Dynamic World) & $0.83$ & $0.66$ & Shortwave albedo (MODIS) & $0.87$ & $0.90$ \\
    Canopy cover (GEDI) & $0.92$ & $0.83$ & Shrub and scrub (Dynamic World) & $0.78$ & $0.83$ \\
    Canopy height & $0.91$ & $0.87$ & Slope steepness & $0.69$ & $0.54$ \\
    Crops (Dynamic World) & $0.78$ & $0.85$ & Snow and ice (Dynamic World) & $0.84$ & $0.65$ \\
    Daytime land-surface temperature (MODIS) & $0.91$ & $0.87$ & Soil bulk density (OpenLandMap) & $0.85$ & $0.61$ \\
    Distance to nearest road (GRIP) & $0.47^\dagger$ & $0.36^\dagger$ & Soil clay content (OpenLandMap) & $0.59$ & $0.50$ \\
    Elevation & $0.90$ & $0.90$ & Soil organic carbon (OpenLandMap) & $0.75$ & $0.54$ \\
    Flooded vegetation (Dynamic World) & $0.37^\dagger$ & $0.44^\dagger$ & Soil pH (OpenLandMap) & $0.92$ & $0.89$ \\
    Foliage height diversity (GEDI) & $0.92$ & $0.85$ & Soil water capacity at 33 kPa (OpenLandMap) & $0.80$ & $0.45^\dagger$ \\
    Grass (Dynamic World) & $0.70$ & $0.69$ & Topographic position index & $0.11^\dagger$ & $0.04^\dagger$ \\
    Impervious surface (NLCD) & $0.81$ & $0.68$ & Topographic wetness index & $0.44^\dagger$ & $0.24^\dagger$ \\
    Mean air temperature (PRISM) & $0.89$ & $0.86$ & Travel time to nearest city & $0.67$ & $0.55$ \\
    Mean dewpoint temperature (PRISM; column is misnamed) & $0.89$ & $0.92$ & Tree cover, 2000 (Hansen) & $0.88$ & $0.81$ \\
    Mean downward solar radiation (GRIDMET) & $0.80$ & $0.82$ & Trees (Dynamic World) & $0.93$ & $0.81$ \\
    Mean EVI greenness (MODIS) & $0.93$ & $0.92$ & Tropospheric NO$_2$ column (Sentinel-5P) & $0.53$ & $0.49^\dagger$ \\
    Mean leaf area index (MODIS) & $0.93$ & $0.82$ & Upstream flow accumulation (HydroSHEDS, log10) & $0.13^\dagger$ & $0.11^\dagger$ \\
    Mean NDVI greenness (MODIS) & $0.95$ & $0.94$ & Volumetric soil moisture (ERA5) & $0.84$ & $0.72$ \\
    Mean snow cover (MODIS) & $0.86$ & $0.18^\dagger$ & Water (Dynamic World) & $0.95$ & $0.88$ \\
    Mean vapor pressure deficit (GRIDMET) & $0.84$ & $0.83$ & Wettest-month precipitation (PRISM) & $0.81$ & $0.62$ \\
    \bottomrule
  \end{tabular}
  \end{adjustbox}

  \vspace{6pt}
  \begin{adjustbox}{max width=\textwidth}
  \begin{tabular}{lrr@{\hskip 14pt}lrr}
    \toprule
    Class & CA & TX & Class & CA & TX \\
    \midrule
    Tree cover (ESA) & $0.98$ & $0.93$ & Silicic residual (Lithology) & $0.87$ & -- \\
    Shrubland (ESA) & $0.90$ & $0.95$ & Colluvial sediment (Lithology) & -- & $0.91$ \\
    Grassland (ESA) & $0.92$ & $0.85$ & Eolian sediment, coarse (Lithology) & -- & $0.95$ \\
    Cropland (ESA) & -- & $0.97$ & Saline lake sediment (Lithology) & $0.95$ & -- \\
    Bare/sparse vegetation (ESA) & $0.98$ & -- & Alluvium and coastal sediment, fine (Lithology) & $0.93$ & $0.85$ \\
    Upper slope (warm) (Landform) & $0.73$ & $0.80$ & Evergreen forest (NLCD) & $0.98$ & $0.96$ \\
    Upper slope (Landform) & $0.76$ & -- & Shrub/scrub (NLCD) & $0.92$ & $0.94$ \\
    Upper slope (flat) (Landform) & $0.89$ & $0.77$ & Grassland/herbaceous (NLCD) & $0.91$ & $0.85$ \\
    Lower slope (warm) (Landform) & $0.74$ & $0.79$ & Pasture/hay (NLCD) & -- & $0.95$ \\
    Lower slope (Landform) & $0.76$ & -- & Cultivated crops (NLCD) & $1.00$ & $0.97$ \\
    Lower slope (flat) (Landform) & $0.92$ & $0.73$ & Clay loam (USDA texture) & -- & $0.83$ \\
    Valley (Landform) & $0.73$ & $0.63^\dagger$ & Sandy clay loam (USDA texture) & -- & $0.92$ \\
    Carbonate (Lithology) & $0.89$ & $0.93$ & Loam (USDA texture) & $0.91$ & $0.85$ \\
    Non-carbonate (Lithology) & $0.88$ & $0.87$ & Sandy loam (USDA texture) & $0.91$ & $0.87$ \\
    \bottomrule
  \end{tabular}
  \end{adjustbox}
  \end{footnotesize}
  \end{center}
\end{table*}

\paragraph{Fitting.}
Each concept vector is fitted by ridge regression of the covariate on the
embedding, used as distributed with no rescaling of its dimensions, and with
an intercept. For a concept with $N$ labeled cells and design matrix $X$
(centered), the weights are $\bm{w} = (X^{\!\top}X + \alpha I)^{-1}X^{\!\top}\bm{y}$
with $\alpha = 0.1\,N\,\bar{v}$, where $\bar{v}$ is the mean variance of the
embedding's dimensions, and $\bm{c} = \bm{w}/\|\bm{w}\|$. The penalty is the
same for every concept and GFM. Binary concepts are fitted by
the same regression on the $0/1$ indicator. Five right-skewed covariates (night
lights, population density, built surface, surface runoff and slope) are fitted
on $\log(1+y)$, since on the raw scale a few extreme cells set the direction.

\paragraph{Choice of the penalty.}
The penalty trades how precisely a vector reads its concept against how much
of the models the vocabulary explains. A small penalty gives each vector the
direction that best decodes the concept, which can rest on low-variance
dimensions that the downstream model barely uses. A large one moves each vector
toward the direction along which the embedding covaries with the concept, and
the vectors of related concepts become more alike.
Table~\ref{tab:lambda} compares $0.01$, $0.1$ and $1$ on the reported models.
At $0.01$ the vectors decode their concepts best but explain the models
markedly less. At $1$ fidelity is highest, but the vectors decode their
concepts less well and about two thirds more pairs of them are close. We use $0.1$,
which decodes the concepts nearly as well as $0.01$ and comes within $0.03$ (regression) and $0.07$ (classification) of
the fidelity at $1$.

\begin{table}[h]
  \caption{Penalty of the concept vectors. Held-out $R^2$: median over the
  continuous concepts, fitted on four folds of spatial blocks and scored on
  the fifth. AUC: median over the binary concepts. Close pairs: percentage
  of pairs of concept vectors with $|\cos| > 0.5$. Fidelity: median over the
  reported models.
  Mean $\pm$ standard deviation over the five GFMs and two regions.}
  \label{tab:lambda}
  \begin{center}
  \begin{small}
  \setlength{\tabcolsep}{3pt}
  \begin{adjustbox}{max width=\linewidth}
  \begin{tabular}{lccccc}
    \toprule
    & Held-out & & Close & \multicolumn{2}{c}{Fidelity} \\
    \cmidrule(lr){5-6}
    Penalty & $R^2$ & AUC & pairs (\%) & Regr. & Class. \\
    \midrule
    $0.01$ & $0.85 \pm 0.02$ & $0.91 \pm 0.01$ & $5.0 \pm 2.1$ & $0.74 \pm 0.14$ & $0.57 \pm 0.16$ \\
    $\mathbf{0.1}$ & $0.84 \pm 0.03$ & $0.91 \pm 0.01$ & $7.1 \pm 2.6$ & $0.89 \pm 0.05$ & $0.82 \pm 0.06$ \\
    $1$ & $0.80 \pm 0.03$ & $0.89 \pm 0.01$ & $12.1 \pm 4.0$ & $0.92 \pm 0.02$ & $0.89 \pm 0.02$ \\
    \bottomrule
  \end{tabular}
  \end{adjustbox}
  \end{small}
  \end{center}
\end{table}

\paragraph{Targets defined on part of a region.}
Concept vectors are fitted on all cells, except for a target defined on fewer
than $90\%$ of an embedding's cells, whose vocabulary is refitted on that
target's cells. Among the reported targets this applies over California to MODIS
evapotranspiration, gross primary productivity and the five crop-type
classifiers, and over Texas to biomass and the four crop-type classifiers
(crop types on cropland cells only). A concept vector fitted over the whole region need
not be the direction along which the concept varies within such a subset.

\paragraph{Withheld concepts.}
For the purposes of our testing, a target must not be explained by a copy of itself. For every regression and
classification target we withhold three kinds of concept. They are (i) a concept that is
the same quantity as the target, from the same or another product, together
with the same quantity in the vocabulary's other products, (ii) a concept that
is computed from the target (the inputs of
the two evapotranspiration products, for example), or that comes
from the same source product, and (iii) any remaining concept whose rank
correlation with the target over the cells is at least $0.9$ in absolute value.
The first two are a fixed list and the third is computed.
Table~\ref{tab:targets} gives the result (column \emph{Withheld concepts}). Of
the $17$ targets, $16$ withhold at least one concept.
Elevation withholds the most ($13$ over California), namely the elevation concept, the terrain
concepts computed from an elevation model, and the four PRISM climate concepts, whose
grids are interpolated with an elevation model. Each land-cover class withholds
the same class in the vocabulary's land-cover products and closely related
products (for tree cover the GEDI and Hansen tree cover, for developed land the
GHSL built surface), and the vegetation and crop
types withhold nothing.

\begin{table*}[p]
  \caption{Provenance of the candidate concepts, continued in Table~\ref{tab:sources_conceptsb}. Every product except GEDI is read through Google Earth Engine at the grid point by \texttt{reduceRegions} with a mean reducer at a scale of $1000$\,m. Time-varying products are reduced over the calendar year $2023$, by the mean of their values, or the sum for precipitation, runoff and evapotranspiration and the maximum for peak NDVI and wettest-month precipitation. Flow accumulation is $\log_{10}$ of the upstream cell count, the topographic wetness index is $\ln(A+1)-\ln\tan\max(\beta,0.1^\circ)$ with $A$ the flow accumulation and $\beta$ the SRTM slope, growth in built surface is the $2020$ minus the $2000$ epoch, and albedo is white-sky. The reduction and scale factor of every product are listed in the code release. $^a$Binary concept, the indicator of the class code. Every class that covers at least $5\%$ of a region's cells is a candidate in that region. Table~\ref{tab:concepts} gives the concepts that each region's vocabulary keeps. $^b$Footprints with \texttt{l2b\_quality\_flag}$\,=1$, \texttt{degrade\_flag}$\,=0$ and \texttt{sensitivity}$\,\ge0.95$, April $2019$ to December $2023$, averaged over the grid cell at $25$\,m. Non-empty for $96.4\%$ of the cells in California and $99.1\%$ in Texas.}
  \label{tab:sources_conceptsa}
  \begin{center}
  \begin{footnotesize}
  \setlength{\tabcolsep}{3pt}
  \begin{tabular}{>{\raggedright\arraybackslash}p{5.6cm}>{\raggedright\arraybackslash}p{7.2cm}>{\raggedright\arraybackslash}p{3.4cm}}
    \toprule
    Concepts & Asset & Band \\
    \midrule
    \multicolumn{3}{l}{\emph{Terrain}} \\
    Elevation & \texttt{USGS/\allowbreak{}SRTMGL1\_\allowbreak{}003} & \texttt{elevation} \\
    Slope & \texttt{USGS/\allowbreak{}SRTMGL1\_\allowbreak{}003} & \texttt{elevation} \\
    Flow accumulation (log) & \texttt{WWF/\allowbreak{}HydroSHEDS/\allowbreak{}15ACC} & \texttt{b1} \\
    Topographic wetness index & \texttt{WWF/\allowbreak{}HydroSHEDS/\allowbreak{}15ACC}; \texttt{USGS/\allowbreak{}SRTMGL1\_\allowbreak{}003} & \texttt{b1}, \texttt{elevation} \\
    Topographic position index & \texttt{CSP/\allowbreak{}ERGo/\allowbreak{}1\_\allowbreak{}0/\allowbreak{}US/\allowbreak{}mTPI} & \texttt{elevation} \\
    Landform: upper slope (warm, normal, flat), lower slope (warm, normal, flat), valley$^a$ & \texttt{CSP/\allowbreak{}ERGo/\allowbreak{}1\_\allowbreak{}0/\allowbreak{}US/\allowbreak{}landforms} & \texttt{constant} \\
    \midrule
    \multicolumn{3}{l}{\emph{Geology and soil}} \\
    Lithology: carbonate, non-carbonate, silicic residual, saline lake sediment, fine alluvial and coastal sediment, colluvial sediment, coarse eolian sediment$^a$ & \texttt{CSP/\allowbreak{}ERGo/\allowbreak{}1\_\allowbreak{}0/\allowbreak{}US/\allowbreak{}lithology} & \texttt{b1} \\
    Clay fraction & \texttt{OpenLandMap/\allowbreak{}SOL/\allowbreak{}SOL\_\allowbreak{}CLAY-WFRACTION\_\allowbreak{}USDA-3A1A1A\_\allowbreak{}M/\allowbreak{}v02} & \texttt{b0} \\
    Organic carbon & \texttt{OpenLandMap/\allowbreak{}SOL/\allowbreak{}SOL\_\allowbreak{}ORGANIC-CARBON\_\allowbreak{}USDA-6A1C\_\allowbreak{}M/\allowbreak{}v02} & \texttt{b0} \\
    pH & \texttt{OpenLandMap/\allowbreak{}SOL/\allowbreak{}SOL\_\allowbreak{}PH-H2O\_\allowbreak{}USDA-4C1A2A\_\allowbreak{}M/\allowbreak{}v02} & \texttt{b0} \\
    Water content at $33$\,kPa & \texttt{OpenLandMap/\allowbreak{}SOL/\allowbreak{}SOL\_\allowbreak{}WATERCONTENT-33KPA\_\allowbreak{}USDA-4B1C\_\allowbreak{}M/\allowbreak{}v01} & \texttt{b0} \\
    Bulk density & \texttt{OpenLandMap/\allowbreak{}SOL/\allowbreak{}SOL\_\allowbreak{}BULKDENS-FINEEARTH\_\allowbreak{}USDA-4A1H\_\allowbreak{}M/\allowbreak{}v02} & \texttt{b0} \\
    Texture class: loam, sandy loam, clay loam, sandy clay loam$^a$ & \texttt{OpenLandMap/\allowbreak{}SOL/\allowbreak{}SOL\_\allowbreak{}TEXTURE-CLASS\_\allowbreak{}USDA-TT\_\allowbreak{}M/\allowbreak{}v02} & \texttt{b0} \\
    \midrule
    \multicolumn{3}{l}{\emph{Vegetation}} \\
    Mean NDVI, peak NDVI, mean EVI & \texttt{MODIS/\allowbreak{}061/\allowbreak{}MOD13A2} & \texttt{NDVI}, \texttt{EVI} \\
    Mean leaf area index & \texttt{MODIS/\allowbreak{}061/\allowbreak{}MOD15A2H} & \texttt{Lai\_\allowbreak{}500m} \\
    Tree cover in $2000$ & \texttt{UMD/\allowbreak{}hansen/\allowbreak{}global\_\allowbreak{}forest\_\allowbreak{}change\_\allowbreak{}2024\_\allowbreak{}v1\_\allowbreak{}12} & \texttt{treecover2000} \\
    Canopy height & \texttt{users/\allowbreak{}nlang/\allowbreak{}ETH\_\allowbreak{}GlobalCanopyHeight\_\allowbreak{}2020\_\allowbreak{}10m\_\allowbreak{}v1} & \texttt{b1} \\
    Canopy cover, plant area index, foliage height diversity$^b$ & \texttt{LARSE/\allowbreak{}GEDI/\allowbreak{}GEDI02\_\allowbreak{}B\_\allowbreak{}002\_\allowbreak{}MONTHLY} & \texttt{cover}, \texttt{pai}, \texttt{fhd\_\allowbreak{}normal} \\
    \bottomrule
  \end{tabular}
  \end{footnotesize}
  \end{center}
\end{table*}

\begin{table*}[p]
  \caption{Provenance of the candidate concepts, continued from Table~\ref{tab:sources_conceptsa}. Every product except GEDI is read through Google Earth Engine at the grid point by \texttt{reduceRegions} with a mean reducer at a scale of $1000$\,m. Time-varying products are reduced over the calendar year $2023$, by the mean of their values, or the sum for precipitation, runoff and evapotranspiration and the maximum for peak NDVI and wettest-month precipitation. Flow accumulation is $\log_{10}$ of the upstream cell count, the topographic wetness index is $\ln(A+1)-\ln\tan\max(\beta,0.1^\circ)$ with $A$ the flow accumulation and $\beta$ the SRTM slope, growth in built surface is the $2020$ minus the $2000$ epoch, and albedo is white-sky. The reduction and scale factor of every product are listed in the code release. $^a$Binary concept, the indicator of the class code. Every class that covers at least $5\%$ of a region's cells is a candidate in that region. Table~\ref{tab:concepts} gives the concepts that each region's vocabulary keeps.}
  \label{tab:sources_conceptsb}
  \begin{center}
  \begin{footnotesize}
  \setlength{\tabcolsep}{3pt}
  \begin{tabular}{>{\raggedright\arraybackslash}p{5.6cm}>{\raggedright\arraybackslash}p{7.2cm}>{\raggedright\arraybackslash}p{3.4cm}}
    \toprule
    Concepts & Asset & Band \\
    \midrule
    \multicolumn{3}{l}{\emph{Land cover}} \\
    Dynamic World: water, trees, grass, flooded vegetation, crops, shrub and scrub, built, bare, snow and ice & \texttt{GOOGLE/\allowbreak{}DYNAMICWORLD/\allowbreak{}V1} & \texttt{water}, \texttt{trees}, \texttt{grass}, \texttt{flooded\_\allowbreak{}vegetation}, \texttt{crops}, \texttt{shrub\_\allowbreak{}and\_\allowbreak{}scrub}, \texttt{built}, \texttt{bare}, \texttt{snow\_\allowbreak{}and\_\allowbreak{}ice} \\
    ESA WorldCover: tree cover, shrubland, grassland, bare or sparse vegetation, cropland$^a$ & \texttt{ESA/\allowbreak{}WorldCover/\allowbreak{}v200} & \texttt{Map} \\
    NLCD: evergreen forest, shrub and scrub, grassland, cultivated crops, pasture and hay$^a$ & \texttt{USGS/\allowbreak{}NLCD\_\allowbreak{}RELEASES/\allowbreak{}2021\_\allowbreak{}REL/\allowbreak{}NLCD/\allowbreak{}2021} & \texttt{landcover} \\
    NLCD impervious surface & \texttt{USGS/\allowbreak{}NLCD\_\allowbreak{}RELEASES/\allowbreak{}2021\_\allowbreak{}REL/\allowbreak{}NLCD/\allowbreak{}2021} & \texttt{impervious} \\
    \midrule
    \multicolumn{3}{l}{\emph{Climate and water}} \\
    Annual and wettest-month precipitation & \texttt{OREGONSTATE/\allowbreak{}PRISM/\allowbreak{}ANm} & \texttt{ppt} \\
    Mean air temperature, mean dewpoint & \texttt{OREGONSTATE/\allowbreak{}PRISM/\allowbreak{}ANm} & \texttt{tmean}, \texttt{tdmean} \\
    Vapor pressure deficit, wind speed, downward solar radiation & \texttt{IDAHO\_\allowbreak{}EPSCOR/\allowbreak{}GRIDMET} & \texttt{vpd}, \texttt{vs}, \texttt{srad} \\
    Soil moisture (top layer) & \texttt{ECMWF/\allowbreak{}ERA5\_\allowbreak{}LAND/\allowbreak{}MONTHLY\_\allowbreak{}AGGR} & \texttt{volumetric\_\allowbreak{}soil\_\allowbreak{}water\_\allowbreak{}layer\_\allowbreak{}1} \\
    Surface runoff, evapotranspiration & \texttt{ECMWF/\allowbreak{}ERA5\_\allowbreak{}LAND/\allowbreak{}MONTHLY\_\allowbreak{}AGGR} & \texttt{surface\_\allowbreak{}runoff\_\allowbreak{}sum}, \texttt{total\_\allowbreak{}evaporation\_\allowbreak{}sum} \\
    \midrule
    \multicolumn{3}{l}{\emph{Surface energy, snow}} \\
    Daytime and night-time land-surface temperature & \texttt{MODIS/\allowbreak{}061/\allowbreak{}MOD11A2} & \texttt{LST\_\allowbreak{}Day\_\allowbreak{}1km}, \texttt{LST\_\allowbreak{}Night\_\allowbreak{}1km} \\
    Shortwave albedo & \texttt{MODIS/\allowbreak{}061/\allowbreak{}MCD43A3} & \texttt{Albedo\_\allowbreak{}WSA\_\allowbreak{}shortwave} \\
    Snow cover & \texttt{MODIS/\allowbreak{}061/\allowbreak{}MOD10A1} & \texttt{NDSI\_\allowbreak{}Snow\_\allowbreak{}Cover} \\
    \midrule
    \multicolumn{3}{l}{\emph{Human footprint}} \\
    Built surface & \texttt{JRC/\allowbreak{}GHSL/\allowbreak{}P2023A/\allowbreak{}GHS\_\allowbreak{}BUILT\_\allowbreak{}S} & \texttt{built\_\allowbreak{}surface} \\
    Growth in built surface since $2000$ & \texttt{JRC/\allowbreak{}GHSL/\allowbreak{}P2023A/\allowbreak{}GHS\_\allowbreak{}BUILT\_\allowbreak{}S} & \texttt{built\_\allowbreak{}surface} \\
    Population density & \texttt{CIESIN/\allowbreak{}GPWv411/\allowbreak{}GPW\_\allowbreak{}Population\_\allowbreak{}Density} & \texttt{population\_\allowbreak{}density} \\
    Night lights & \texttt{NOAA/\allowbreak{}VIIRS/\allowbreak{}DNB/\allowbreak{}MONTHLY\_\allowbreak{}V1/\allowbreak{}VCMCFG} & \texttt{avg\_\allowbreak{}rad} \\
    Distance to the nearest road & \texttt{projects/\allowbreak{}sat-io/\allowbreak{}open-datasets/\allowbreak{}GRIP4/\allowbreak{}North-America} & (vector) \\
    Travel time to the nearest city & \texttt{projects/\allowbreak{}malariaatlasproject/\allowbreak{}assets/\allowbreak{}accessibility/\allowbreak{}accessibility\_\allowbreak{}to\_\allowbreak{}cities/\allowbreak{}2015\_\allowbreak{}v1\_\allowbreak{}0} & \texttt{accessibility} \\
    Tropospheric NO$_2$ column & \texttt{COPERNICUS/\allowbreak{}S5P/\allowbreak{}OFFL/\allowbreak{}L3\_\allowbreak{}NO2} & \texttt{tropospheric\_\allowbreak{}NO2\_\allowbreak{}column\_\allowbreak{}number\_\allowbreak{}density} \\
    \bottomrule
  \end{tabular}
  \end{footnotesize}
  \end{center}
\end{table*}

\begin{table*}[p]
  \caption{Provenance of the targets. Each is read through Google Earth Engine at the grid point by \texttt{reduceRegions} at a scale of $1000$\,m, with a mean reducer for the regression targets and a mode reducer for the classification products. Time-varying regression targets are reduced over the calendar year $2023$, by the sum for evapotranspiration and gross primary productivity and the mean otherwise. Relative evapotranspiration is $\sum\text{aet}/\max(\sum\text{pet},1)$ over the months, an amplitude is the maximum minus the minimum of the calendar-month means, the NDVI anomaly is the $2023$ mean minus the mean of the $2001$--$2020$ annual means, the population target is $\ln(1+\text{count})$, the settlement class is its code ($10$--$30$) used as a number, albedo is black-sky, and water occurrence is $0$ on land. A classification target is the indicator of one class code, and the crop types are defined on cultivated cells only. The classes are LCMAP codes 1--5 and 8 over California and 1--6 and 8 over Texas, LANDFIRE codes 3080, 3082, 3087, 3019, 3153, 3028, 3184 and 3027 over California and 3204, 3393, 3095, 3100, 3560, 3132, 3383 and 3074 over Texas, and Cropland Data Layer codes 66--69, 71, 72, 75--77, 204, 210--212, 215, 217, 220 and 223 (tree and vine crops), 75, 36, 69 and 3 over California and 2, 24, 4 and 1 over Texas. The reduction and scale factor of every target are listed in the code release.}
  \label{tab:sources_targets}
  \begin{center}
  \begin{footnotesize}
  \setlength{\tabcolsep}{3pt}
  \begin{tabular}{>{\raggedright\arraybackslash}p{5.6cm}>{\raggedright\arraybackslash}p{7.2cm}>{\raggedright\arraybackslash}p{3.4cm}}
    \toprule
    Target & Asset & Band \\
    \midrule
    \multicolumn{3}{l}{\emph{Climate and water}} \\
    Annual evapotranspiration (MODIS) & \texttt{MODIS/\allowbreak{}061/\allowbreak{}MOD16A2} & \texttt{ET} \\
    Annual evapotranspiration (OpenET) & \texttt{projects/\allowbreak{}openet/\allowbreak{}assets/\allowbreak{}ensemble/\allowbreak{}conus/\allowbreak{}gridmet/\allowbreak{}monthly/\allowbreak{}v2\_\allowbreak{}0} & \texttt{et\_\allowbreak{}ensemble\_\allowbreak{}mad} \\
    Relative evapotranspiration & \texttt{IDAHO\_\allowbreak{}EPSCOR/\allowbreak{}TERRACLIMATE} & \texttt{aet}, \texttt{pet} \\
    Soil moisture, annual mean & \texttt{IDAHO\_\allowbreak{}EPSCOR/\allowbreak{}TERRACLIMATE} & \texttt{soil} \\
    \midrule
    \multicolumn{3}{l}{\emph{Vegetation}} \\
    Aboveground biomass density & \texttt{LARSE/\allowbreak{}GEDI/\allowbreak{}GEDI04\_\allowbreak{}B\_\allowbreak{}002} & \texttt{MU} \\
    Annual gross primary productivity & \texttt{MODIS/\allowbreak{}061/\allowbreak{}MOD17A2H} & \texttt{Gpp} \\
    Tree canopy cover, year $2000$ & \texttt{UMD/\allowbreak{}hansen/\allowbreak{}global\_\allowbreak{}forest\_\allowbreak{}change\_\allowbreak{}2023\_\allowbreak{}v1\_\allowbreak{}11} & \texttt{treecover2000} \\
    Annual amplitude of NDVI & \texttt{MODIS/\allowbreak{}061/\allowbreak{}MOD13A2} & \texttt{NDVI} \\
    NDVI anomaly & \texttt{MODIS/\allowbreak{}061/\allowbreak{}MOD13A2} & \texttt{NDVI} \\
    \midrule
    \multicolumn{3}{l}{\emph{Soil}} \\
    Soil pH, $100$--$200$\,cm & \texttt{projects/\allowbreak{}soilgrids-isric/\allowbreak{}phh2o\_\allowbreak{}mean} & \texttt{phh2o\_\allowbreak{}100-200cm\_\allowbreak{}mean} \\
    \midrule
    \multicolumn{3}{l}{\emph{Human footprint}} \\
    Population count, $2020$ & \texttt{JRC/\allowbreak{}GHSL/\allowbreak{}P2023A/\allowbreak{}GHS\_\allowbreak{}POP/\allowbreak{}2020} & \texttt{population\_\allowbreak{}count} \\
    Settlement class, $2020$ & \texttt{JRC/\allowbreak{}GHSL/\allowbreak{}P2023A/\allowbreak{}GHS\_\allowbreak{}SMOD\_\allowbreak{}V2-0/\allowbreak{}2020} & \texttt{smod\_\allowbreak{}code} \\
    \midrule
    \multicolumn{3}{l}{\emph{Surface energy}} \\
    Shortwave albedo, annual mean & \texttt{MODIS/\allowbreak{}061/\allowbreak{}MCD43A3} & \texttt{Albedo\_\allowbreak{}BSA\_\allowbreak{}shortwave} \\
    Daytime land-surface temperature & \texttt{MODIS/\allowbreak{}061/\allowbreak{}MOD11A2} & \texttt{LST\_\allowbreak{}Day\_\allowbreak{}1km} \\
    Annual amplitude of land-surface temperature & \texttt{MODIS/\allowbreak{}061/\allowbreak{}MOD11A2} & \texttt{LST\_\allowbreak{}Day\_\allowbreak{}1km} \\
    \midrule
    \multicolumn{3}{l}{\emph{Terrain and hydrology}} \\
    Elevation & \texttt{USGS/\allowbreak{}SRTMGL1\_\allowbreak{}003} & \texttt{elevation} \\
    Surface water occurrence & \texttt{JRC/\allowbreak{}GSW1\_\allowbreak{}4/\allowbreak{}GlobalSurfaceWater} & \texttt{occurrence} \\
    \midrule
    \multicolumn{3}{l}{\emph{Classification}} \\
    Land cover: LCMAP primary land cover, 2021 & \texttt{projects/\allowbreak{}sat-io/\allowbreak{}open-datasets/\allowbreak{}LCMAP/\allowbreak{}LCPRI} & (single band) \\
    Vegetation type: LANDFIRE existing vegetation type & \texttt{LANDFIRE/\allowbreak{}Vegetation/\allowbreak{}EVT/\allowbreak{}v1\_\allowbreak{}4\_\allowbreak{}0/\allowbreak{}CONUS} & \texttt{EVT} \\
    Crop type: Cropland Data Layer, 2023 & \texttt{USDA/\allowbreak{}NASS/\allowbreak{}CDL} & \texttt{cropland}, \texttt{cultivated} \\
    \bottomrule
  \end{tabular}
  \end{footnotesize}
  \end{center}
\end{table*}

\section{Models and fidelity}
\label{app:targets}
Table~\ref{tab:targets} lists the reported regression targets and
Table~\ref{tab:clstargets} the classification targets in both regions, the
land-cover classes present and the most widespread natural vegetation types
and crops. 

The MLPs are trained with Adam at a learning rate of $10^{-3}$. Each of the
five folds of $0.5^\circ$ blocks is held out in turn, and the epoch count with
the best mean held-out score is selected ($R^2$ or AUC, from $13$ values
between $10$ and $900$). The model that is explained is trained on all cells
with a valid label, for the same number of optimization steps. We explain this
single model and not the fold models, since each fold model is a different
function and an attribution field stitched from them would change across fold
boundaries.

\begin{figure*}[h]
  \begin{center}
  \includegraphics[width=\textwidth]{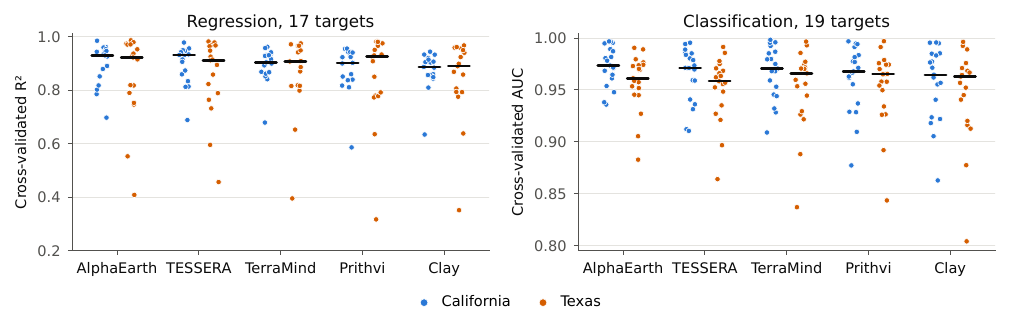}
  \end{center}
  \caption{Five-fold cross-validated accuracy of the downstream models on each
  GFM, $R^2$ of the $17$ regression models (left) and AUC of the $19$
  classifiers (right), one point per target. Bars mark the medians.}
  \label{fig:accuracy}
\end{figure*}

Figure~\ref{fig:accuracy} shows the cross-validated accuracy of every reported
model. The regression models have a median $R^2$ of $0.89$--$0.93$ per GFM over
California and $0.89$--$0.93$ over Texas, where the weakest has $0.32$. The
classifiers have a median AUC of $0.96$--$0.97$ in both regions, and none is
below $0.80$. Of the $170$ regression models,
$5$ have a cross-validated $R^2$ below $0.5$, the five models of the NDVI
anomaly over Texas. We keep them,
since the explanation describes the model it is given whatever its accuracy.

\begin{table}[p]
  \caption{The $17$ regression targets. All refer to $2023$ unless a
  period is given. \emph{Withheld concepts}: concepts removed from the
  vocabulary for that target over California under the rule of Appendix~\ref{app:concepts}.
  \emph{Evaluated in}: prior work that evaluates an
  Earth-observation embedding on the quantity, a similar quantity, or on the quantity it is derived
  from. A: AlphaEarth \citep{alphaearth}; M: MOSAIKS \citep{rolf2021mosaiks};
  T: TESSERA \citep{feng2026tessera}; P: Prithvi-EO-2.0
  \citep{szwarcman2026prithvi}; G: PANGAEA \citep{marsocci2024pangaea}; R:
  \citet{rahman_physically_2026}.}
  \label{tab:targets}
  \begin{center}
  \begin{footnotesize}
  \setlength{\tabcolsep}{3pt}
  \begin{adjustbox}{max width=\linewidth, max totalheight=0.9\textheight}
  \begin{tabular}{>{\raggedright\arraybackslash}p{1.5cm}>{\raggedright\arraybackslash}p{4.0cm}>{\raggedright\arraybackslash}p{3.4cm}>{\raggedright\arraybackslash}p{6.2cm}>{\raggedright\arraybackslash}p{1.3cm}}
    \toprule
    Domain & Target & Source & Withheld concepts & Evaluated in \\
    \midrule
    Climate and water & Annual evapotranspiration & MODIS MOD16A2 \citep{mu2011mod16} & Evapotranspiration, leaf area index, albedo & A, R \\
 & Annual evapotranspiration & OpenET ensemble \citep{melton2022openet} & Evapotranspiration, NDVI and EVI, albedo, day and night LST, gridMET weather (2) & A, R \\
 & Relative evapotranspiration (actual / potential) & TerraClimate \citep{abatzoglou2018terraclimate} & Evapotranspiration, precipitation & A, R \\
 & Soil moisture, annual mean & TerraClimate \citep{abatzoglou2018terraclimate} & Soil moisture & R \\
    \addlinespace
    Vegetation & Aboveground biomass density & GEDI L4B \citep{dubayah2022gedil4b} & GEDI canopy structure & T, P, G \\
 & Annual gross primary productivity & MODIS MOD17A2H \citep{running2004mod17} & Bare ground, leaf area index, NDVI and EVI & P \\
 & Tree canopy cover, year 2000 & Hansen Global Forest Change \citep{hansen2013gfc} & GEDI canopy cover, tree cover (4 products) & M, R \\
 & Annual amplitude of NDVI & MODIS MOD13A2 \citep{huete2002mod13} & NDVI and EVI & R \\
 & NDVI, 2023 anomaly from 2001--2020 & MODIS MOD13A2 \citep{huete2002mod13} & -- & R \\
    \addlinespace
    Soil & Soil pH, 100--200\,cm & SoilGrids \citep{poggio2021soilgrids} & Soil pH & R \\
    \addlinespace
    Human footprint & Population count (log), 2020 & GHSL \citep{schiavina2023ghspop} & Population density, built surface (3 products) & M, R \\
 & Settlement class (degree of urbanization), 2020 & GHSL \citep{schiavina2023ghssmod} & Population density, built surface (3 products) & M, R \\
    \addlinespace
    Surface energy & Black-sky shortwave albedo, annual mean & MODIS MCD43A3 \citep{schaaf2002mcd43} & Albedo & R \\
 & Daytime land-surface temperature, annual mean & MODIS MOD11A2 \citep{wan2014mod11} & Day and night LST & R \\
 & Annual amplitude of land-surface temperature & MODIS MOD11A2 \citep{wan2014mod11} & Day and night LST & R \\
    \addlinespace
    Terrain and hydrology & Elevation & SRTM \citep{farr2007srtm} & Elevation, slope, landform classes, PRISM climate & M, R \\
 & Surface water occurrence, 1984--2021 & JRC Global Surface Water \citep{pekel2016gsw} & Open water &  P, G \\
    \bottomrule
  \end{tabular}
  \end{adjustbox}
  \end{footnotesize}
  \end{center}
\end{table}

\begin{table}[t]
  \caption{The $19$ binary classification targets in each region, one target
  per class. \emph{Withheld concepts}: as in Table~\ref{tab:targets}, over
  California. Each land-cover class withholds the same class in the
  vocabulary's land-cover products, and the vegetation and crop types withhold
  none. \emph{Evaluated in}: prior evaluations of Earth-observation embeddings
  on the task, coded as in Table~\ref{tab:targets}. For vegetation type the
  precedent is the classification of tree species and genera.}
  \label{tab:clstargets}
  \begin{center}
  \begin{footnotesize}
\begin{adjustbox}{max width=\linewidth}
  \begin{tabular}{>{\raggedright\arraybackslash}p{1.5cm}>{\raggedright\arraybackslash}p{1.6cm}>{\raggedright\arraybackslash}p{6.4cm}>{\raggedright\arraybackslash}p{1.6cm}>{\raggedright\arraybackslash}p{3.0cm}>{\raggedright\arraybackslash}p{1.1cm}}
    \toprule
    Group & Region & Classes & Defined on & Source & Evaluated in \\
    \midrule
    Land cover      & California & Developed, cropland, grass/shrub, tree cover, water, barren & All cells & LCMAP primary land cover, 2021 \citep{brown2020lcmap} & A, P, G \\
                    & Texas      & Developed, cropland, grass/shrub, tree cover, water, wetland, barren & & & \\
    \addlinespace
    Vegetation type & California & Inter-Mountain Basins big sagebrush shrubland; Mojave mid-elevation mixed desert scrub; Sonora--Mojave creosotebush--white bursage desert scrub; Great Basin pinyon--juniper woodland; Inter-Mountain Basins greasewood flat; Mediterranean California mesic mixed conifer forest; California annual grassland; Mediterranean California dry-mesic mixed conifer forest & All cells & LANDFIRE existing vegetation type, 2014 \citep{rollins2009landfire} & T, A \\
                    & Texas      & Western Great Plains mesquite shrubland; Edwards Plateau limestone shrubland; Apacherian--Chihuahuan mesquite upland scrub; Chihuahuan mixed desert and thornscrub; Tamaulipan mesquite upland shrub; Central mixedgrass prairie grassland; Edwards Plateau limestone woodland; Chihuahuan creosotebush desert scrub & & & \\
    \addlinespace
    Crop type       & California & Tree and vine crops, almonds, alfalfa, grapes, rice & Cropland cells & USDA Cropland Data Layer, 2023 \citep{boryan2011cdl} & A, T, P, G \\
                    & Texas      & Cotton, winter wheat, sorghum, corn & & & \\
    \bottomrule
  \end{tabular}
  \end{adjustbox}
  \end{footnotesize}
  \end{center}
\end{table}

\begin{figure*}[h]
  \begin{center}
  \includegraphics[width=\textwidth]{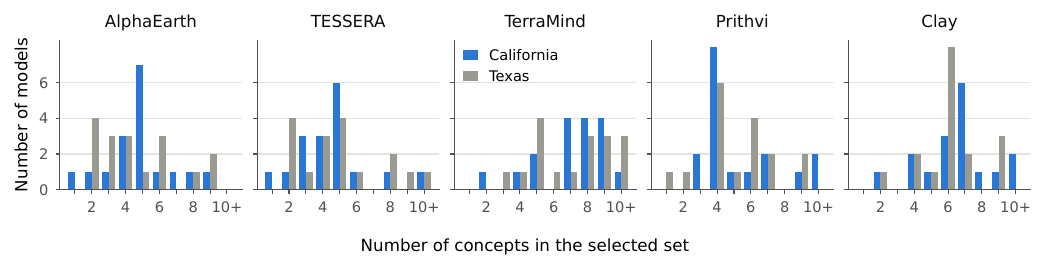}
  \end{center}
  \caption{Number of regression models by size of the selected set, of $17$
  per GFM and region ($J=4096$, first draw).}
  \label{fig:size}
\end{figure*}

\paragraph{Set sizes.}
\label{app:stab}
Figure~\ref{fig:size} gives the distribution of set sizes. The size is not
capped, and the largest set on each GFM has $9$--$13$ concepts over California
and $9$--$11$ over Texas. Sets of ten or more describe $6$ of the $85$
California models and $4$ of the $85$ Texas models.

\begin{figure*}[h]
  \begin{center}
  \includegraphics[width=\textwidth]{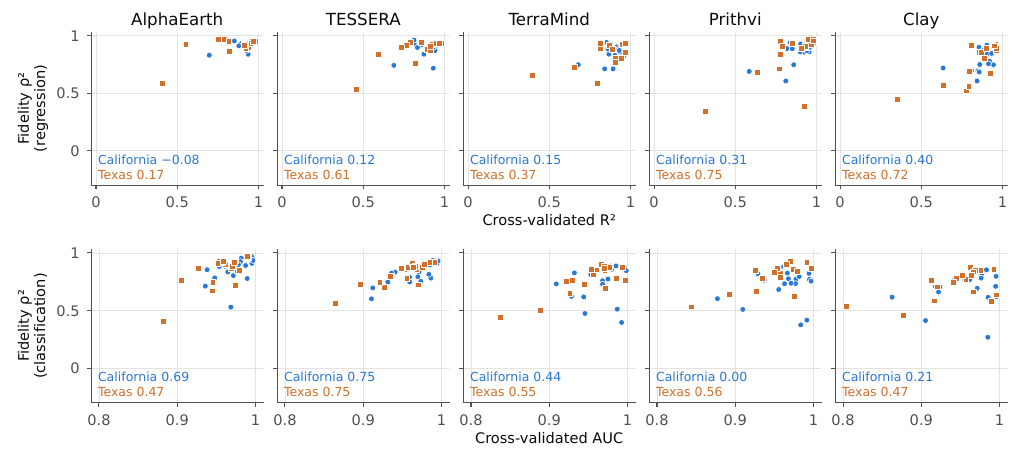}
  \end{center}
  \caption{Fidelity against out-of-sample accuracy, one point per downstream
  model, over California (circles) and Texas (squares). Top: the $17$
  regression targets. Bottom: the $19$ classification targets. The numbers in
  each panel are the rank correlations within each region.}
  \label{fig:fidacc}
\end{figure*}

\paragraph{Fidelity and out-of-sample accuracy.}
\label{app:fidacc}
Fidelity is loosely related to how well a model predicts out of sample
(Figure~\ref{fig:fidacc}). Over the $17$ regression targets, the rank
correlation of fidelity with cross-validated $R^2$ is $-0.08$ to $0.40$ on each GFM
over California and $0.17$--$0.75$ over Texas, and most of the models predict
well.

For classification the rank correlation is $0.00$--$0.75$ over California and
$0.47$--$0.75$ over Texas (Figure~\ref{fig:fidacc}, bottom). It is absent on
Prithvi over California, where the classifiers span a narrow range of accuracy.

\paragraph{Classifiers.}
\label{app:cls}
Table~\ref{tab:main} includes the $19$
binary classifiers of each region, for which the predicted probability is
explained. They are explained somewhat less well than the regression models. A
median of seven to nine concepts explains $0.71$--$0.88$ of the variance of the
predicted probability over California and $0.77$--$0.88$ over Texas.

\begin{figure}[h]
  \begin{center}
  \includegraphics[width=0.5\columnwidth]{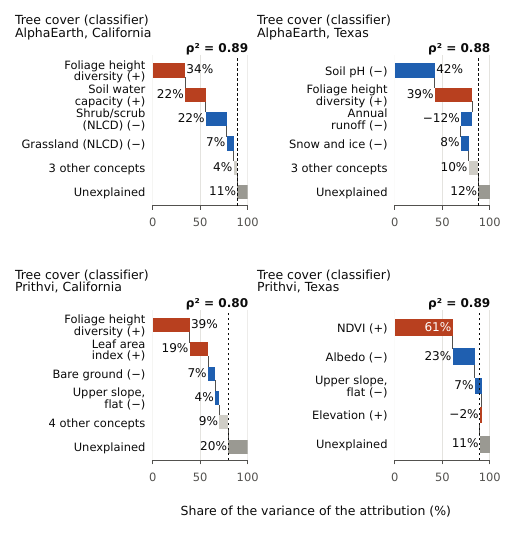}
  \end{center}
  \caption{Global explanations of four classifiers of tree cover, on
  AlphaEarth (top) and Prithvi (bottom), over California (left) and Texas
  (right). Bars and colors as in Figure~\ref{fig:shares}. Beyond the four
  largest, the selected concepts are summed into one light bar.}
  \label{fig:sharescls}
\end{figure}

A predicted probability is read in the same way as a regression output.
Figure~\ref{fig:sharescls} shows the classifiers of tree cover ($16.5\%$ of
the cells over California and $10.5\%$ over Texas) on AlphaEarth and Prithvi.
The five concepts that describe tree cover directly are withheld
(Appendix~\ref{app:concepts}), so each model has to find the class through
other concepts. All five GFM models classify it about equally well (cross-validated
AUC of $0.98$--$0.99$ over California and $0.97$ over Texas) and are explained
at $\rho^2=0.80$--$0.90$. Over California the five agree. Foliage height
diversity, a measure of canopy structure from GEDI, leads on every GFM
($33$--$39\%$). Over Texas they differ. TESSERA keeps foliage height diversity
($55\%$). TerraMind and Prithvi lead with mean NDVI ($35\%$ and $61\%$) and
Clay with plant area index ($30\%$) and daytime land-surface temperature
($19\%$). The AlphaEarth model leads with soil pH ($42\%$), which lowers the
probability, ahead of foliage height diversity ($39\%$). Forest soils are more
acid than the rest of the region (a mean pH of $5.8$ on the tree cells of Texas
against $7.3$ elsewhere), so soil pH marks where forests grow and not what a
tree is. At the same accuracy, the same class is found through canopy
structure, through greenness or through a regional correlate. Under redrawn
baselines the share agreement of all ten models is $0.94$ or more.

\section{Stability}
\label{app:seeds}
\paragraph{Share agreement.}
We compare the reported explanation
with another explanation of the same target by their \emph{share agreement},
the fraction of the explanation's weight that the two have in common. In each
explanation the negative shares are set to zero and the shares are normalized
to sum to one, giving $a_i$ for the reported concepts $i\in S$ and $b_j$ for
the concepts $j$ of the other set. Each concept $j$ of the other set is matched
to the reported concept whose concept vector is closest to its own, and it
brings $c_j\,b_j$ to that concept, where $c_j$ is the squared cosine between
the two concept vectors. Letting $\tilde b_i$ denote the total brought to the
reported concept $i$, the agreement from the reported side is
$\sum_{i\in S} \min(a_i, \tilde b_i)$\inlineeq{eq:agree}, and we average it with the same quantity computed from the other side. It is
$1$ when the two explanations name the same directions with the same shares,
and it falls when either the concepts or their shares differ. 

Table~\ref{tab:stabfull} gives the stability under redrawn baselines for each
GFM and region, over the regression models and the classifiers together. Over
all $36$ models of a GFM, the fraction of redraws that reproduce the reported
explanation rises from $64$--$76\%$ at $J=256$ to $89$--$97\%$ at $J=4096$
over California and from $68$--$72\%$ to $87$--$93\%$ over Texas, and the mean
agreement rises from $0.89$--$0.93$ to $0.96$--$0.98$. The classifiers are less
stable than the regression models. At $J=4096$, $81$--$95\%$ of their redraws
reproduce the reported explanation over California and $81$--$87\%$ over
Texas, against $95$--$100\%$ and $91$--$100\%$ for the regression models.

\begin{table}[h]
  \caption{Stability per GFM. The reported explanation against the other seven baseline draws, at
  $J=256$, $1024$ and $4096$ baselines with the model fixed (means over the
  $36$ models of each GFM in each region, $17$ regression and $19$
  classification). \emph{Share agreement}:
  mean agreement with the redraws. \emph{Reproduced}: percentage of the
  redraws with an agreement of at least $0.9$. Bold: the setting used throughout ($J=4096$).}
  \label{tab:stabfull}
  \begin{center}
  \begin{small}
  \setlength{\tabcolsep}{3pt}
  \begin{adjustbox}{max width=\columnwidth}
  \begin{tabular}{llrrrrrr}
    \toprule
    & & \multicolumn{3}{c}{Share agreement} & \multicolumn{3}{c}{Reproduced (\%)} \\
    \cmidrule(lr){3-5}\cmidrule(lr){6-8}
    Region & GFM & $256$ & $1024$ & $\mathbf{4096}$ & $256$ & $1024$ & $\mathbf{4096}$ \\
    \midrule
    California & AlphaEarth & $0.91$ & $0.96$ & $\mathbf{0.97}$ & $71$ & $89$ & $\mathbf{90}$ \\
               & TESSERA    & $0.89$ & $0.94$ & $\mathbf{0.97}$ & $64$ & $80$ & $\mathbf{89}$ \\
               & TerraMind  & $0.89$ & $0.95$ & $\mathbf{0.98}$ & $65$ & $79$ & $\mathbf{94}$ \\
               & Prithvi    & $0.91$ & $0.94$ & $\mathbf{0.97}$ & $73$ & $81$ & $\mathbf{90}$ \\
               & Clay       & $0.93$ & $0.96$ & $\mathbf{0.98}$ & $76$ & $88$ & $\mathbf{97}$ \\
    \addlinespace
    Texas      & AlphaEarth & $0.89$ & $0.92$ & $\mathbf{0.96}$ & $69$ & $73$ & $\mathbf{89}$ \\
               & TESSERA    & $0.92$ & $0.95$ & $\mathbf{0.97}$ & $72$ & $83$ & $\mathbf{90}$ \\
               & TerraMind  & $0.92$ & $0.95$ & $\mathbf{0.97}$ & $68$ & $79$ & $\mathbf{87}$ \\
               & Prithvi    & $0.91$ & $0.96$ & $\mathbf{0.98}$ & $68$ & $88$ & $\mathbf{93}$ \\
               & Clay       & $0.92$ & $0.95$ & $\mathbf{0.97}$ & $71$ & $82$ & $\mathbf{90}$ \\
    \bottomrule
  \end{tabular}
  \end{adjustbox}
  \end{small}
  \end{center}
\end{table}

\section{Validity tests}
\label{app:validity}

\begin{table}[h]
  \caption{Deletion test per GFM, medians over the $17$ regression models and the $19$
  classifiers of each GFM. A concept is deleted by removing its direction from
  every embedding, and the change in the predictions (for a classifier, the
  predicted probability) is given as a fraction of their variance.
  \emph{Set deleted}: change when the whole selected set (Sel.), or a random
  set of the same size (Rand.), is deleted. \emph{Rank corr.}: each concept of
  the vocabulary is deleted on its own, and the concepts are ranked by the
  change. The entry is the rank correlation of that ranking with the ranking by
  GCA score or by probing score (Prob.).}
  \label{tab:deletionfull}
  \begin{center}
  \begin{small}
  \setlength{\tabcolsep}{2.5pt}
  \begin{adjustbox}{max width=\linewidth}
  \begin{tabular}{lrrrrrrrr}
    \toprule
    & \multicolumn{4}{c}{Regression} & \multicolumn{4}{c}{Classification} \\
    \cmidrule(lr){2-5}\cmidrule(lr){6-9}
    & \multicolumn{2}{c}{Set deleted} & \multicolumn{2}{c}{Rank corr.} & \multicolumn{2}{c}{Set deleted} & \multicolumn{2}{c}{Rank corr.} \\
    \cmidrule(lr){2-3}\cmidrule(lr){4-5}\cmidrule(lr){6-7}\cmidrule(lr){8-9}
    GFM & Sel. & Rand. & GCA & Prob. & Sel. & Rand. & GCA & Prob. \\
    \midrule
    \multicolumn{9}{l}{\emph{California}} \\
    AlphaEarth & $0.96$ & $0.39$ & $0.87$ & $0.67$ & $0.86$ & $0.28$ & $0.75$ & $0.52$ \\
    TESSERA    & $0.93$ & $0.29$ & $0.89$ & $0.71$ & $0.90$ & $0.26$ & $0.76$ & $0.46$ \\
    TerraMind  & $0.71$ & $0.19$ & $0.87$ & $0.62$ & $0.72$ & $0.14$ & $0.82$ & $0.48$ \\
    Prithvi    & $0.96$ & $0.31$ & $0.83$ & $0.53$ & $0.63$ & $0.25$ & $0.84$ & $0.49$ \\
    Clay       & $0.69$ & $0.23$ & $0.85$ & $0.59$ & $0.54$ & $0.12$ & $0.84$ & $0.46$ \\
    \midrule
    \multicolumn{9}{l}{\emph{Texas}} \\
    AlphaEarth & $0.95$ & $0.23$ & $0.89$ & $0.72$ & $0.99$ & $0.38$ & $0.71$ & $0.27$ \\
    TESSERA    & $0.97$ & $0.24$ & $0.84$ & $0.66$ & $0.88$ & $0.30$ & $0.78$ & $0.40$ \\
    TerraMind  & $0.65$ & $0.16$ & $0.82$ & $0.68$ & $0.84$ & $0.12$ & $0.83$ & $0.36$ \\
    Prithvi    & $0.95$ & $0.20$ & $0.86$ & $0.59$ & $0.98$ & $0.31$ & $0.81$ & $0.41$ \\
    Clay       & $0.68$ & $0.14$ & $0.81$ & $0.45$ & $0.61$ & $0.11$ & $0.80$ & $0.39$ \\
    \bottomrule
  \end{tabular}
  \end{adjustbox}
  \end{small}
  \end{center}
\end{table}

\begin{table*}[h]
  \caption{Recovery of planted concepts on $40$ synthetic targets per GFM
  and region, each built from two to five covariates (medians, except the last
  two columns). The selected set is compared with random sets of the same size. Recall and precision
  give partial credit by the similarity of the covariates.
  \emph{Misallocated}: the part of the shares of the selected set assigned to
  the wrong planted concept ($0.35$--$0.40$ over California and $0.38$--$0.45$
  over Texas for random sets with equal shares). \emph{Share corr.}: rank
  correlation, over all planted concepts of the $40$ targets, between the
  planted share and the share recovered for it ($0.24$--$0.36$ for random
  sets). \emph{Named exactly}: percentage of the planted concepts selected by
  name.}
  \label{tab:recoveryfull}
  \begin{center}
  \begin{small}
  \setlength{\tabcolsep}{3.5pt}
  \begin{adjustbox}{max width=\textwidth}
  \begin{tabular}{lrrrrrrrrr}
    \toprule
    & & & \multicolumn{2}{c}{Recall} & \multicolumn{2}{c}{Precision} & & & \\
    \cmidrule(lr){4-5}\cmidrule(lr){6-7}
    GFM & Set size & $\rho^2$ & Selected & Random & Selected & Random & Misallocated & Share corr. & Named exactly (\%) \\
    \midrule
    \multicolumn{10}{l}{\emph{California}} \\
    AlphaEarth & $5$ & $0.92$ & $0.83$ & $0.33$ & $0.66$ & $0.28$ & $0.20$ & $0.60$ & $57$ \\
    TESSERA    & $4.5$ & $0.89$ & $0.82$ & $0.33$ & $0.61$ & $0.29$ & $0.23$ & $0.61$ & $55$ \\
    TerraMind  & $5$ & $0.91$ & $0.92$ & $0.37$ & $0.66$ & $0.29$ & $0.15$ & $0.71$ & $69$ \\
    Prithvi    & $5$ & $0.90$ & $0.75$ & $0.34$ & $0.52$ & $0.29$ & $0.21$ & $0.60$ & $49$ \\
    Clay       & $5$ & $0.89$ & $0.93$ & $0.35$ & $0.73$ & $0.29$ & $0.13$ & $0.70$ & $73$ \\
    \midrule
    \multicolumn{10}{l}{\emph{Texas}} \\
    AlphaEarth & $4$ & $0.92$ & $0.77$ & $0.34$ & $0.62$ & $0.32$ & $0.28$ & $0.51$ & $53$ \\
    TESSERA    & $5$ & $0.91$ & $0.86$ & $0.36$ & $0.56$ & $0.32$ & $0.18$ & $0.54$ & $56$ \\
    TerraMind  & $6$ & $0.91$ & $0.97$ & $0.39$ & $0.71$ & $0.31$ & $0.15$ & $0.68$ & $78$ \\
    Prithvi    & $5$ & $0.93$ & $0.84$ & $0.38$ & $0.65$ & $0.31$ & $0.24$ & $0.57$ & $58$ \\
    Clay       & $5$ & $0.92$ & $0.97$ & $0.34$ & $0.77$ & $0.31$ & $0.17$ & $0.74$ & $72$ \\
    \bottomrule
  \end{tabular}
  \end{adjustbox}
  \end{small}
  \end{center}
\end{table*}

\paragraph{Deletion.}
To delete a set of concept vectors with matrix $V$, we replace each
embedding by
$\bm{x}' = \bm{x} - V(V^\top V)^{-1}V^\top(\bm{x}-\bar{\bm{x}})$, which sets the
component of every cell within their span to its mean over cells and leaves the
rest unchanged. We report
$\sum_{\bm{x}}(f(\bm{x})-f(\bm{x}'))^2/\sum_{\bm{x}}(f(\bm{x})-\bar{f})^2$.
The selected directions carry little of the embedding, a median $2$--$21\%$ of
its variance, against $2$--$19\%$ for the random sets. Deletion moves
embeddings away from the data, and the prediction change exceeds the variance
of the predictions on $24$ of the $85$ California models.
For the classifiers, deleting the selected set changes the predicted
probability by a median $0.54$--$0.99$ of its variance, against $0.11$--$0.38$
for a random set (Table~\ref{tab:deletionfull}). Averaged over the five GFMs
the change is $0.73$ against $0.21$ over California and $0.86$ against $0.24$
over Texas. The GCA score agrees with single-concept deletion at a median rank
correlation of $0.71$--$0.84$ ($0.80$ and $0.78$ averaged over the GFMs), and
probing at $0.27$--$0.52$ ($0.48$ and $0.37$).

\begin{figure*}[h]
  \begin{center}
  \includegraphics[width=\textwidth]{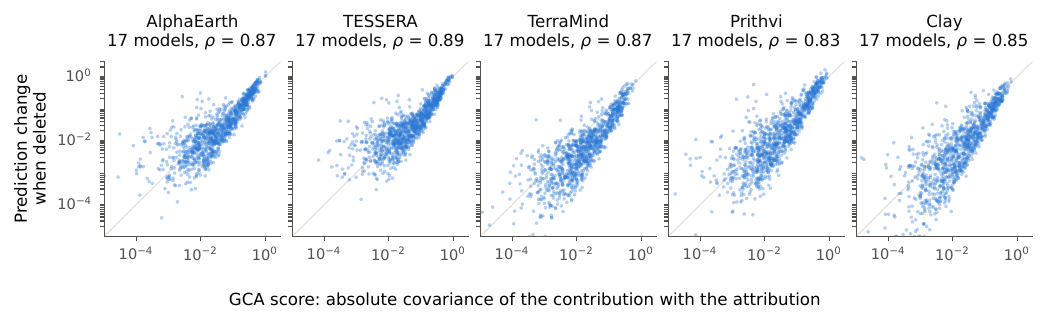}
  \end{center}
  \caption{The absolute covariance of a concept's contribution with the
  attribution, $|\mathrm{Cov}(a_i,\dy)|/\mathrm{Var}(\dy)$, against the change in the model's
  predictions when its direction alone is deleted from the embedding, over
  California. Each point is one concept of the vocabulary on one model. The
  horizontal axis is a fraction of the variance of the attribution and the
  vertical axis a fraction of the variance of the predictions. $\rho$: median
  over the models of the rank correlation between the two.}
  \label{fig:deletion}
\end{figure*}

A contribution estimates the prediction change, so a faithful
attribution should agree with it. The two do not always agree closely. Across the $85$ regression models of a region ($17$ targets on five GFMs), the rank correlation between a concept's GCA score and the prediction change when that concept alone is deleted (Figure~\ref{fig:deletion}) is below $0.7$ on $10$ models over California and $14$ over Texas. Ranking the concepts by sensitivity, the mean absolute derivative of the
model along the concept vector, follows single-direction deletion about as
closely as the GCA score ($0.83$--$0.91$ over California and $0.80$--$0.88$
over Texas, and $0.77$--$0.91$ for the classifiers). A set of the same size
ranked by sensitivity or by probing score is deleted with less effect than the
selected set on every GFM but TESSERA over California, where the sensitivity set has
slightly more (median $0.47$--$0.95$ and $0.45$--$0.92$ of the prediction
variance over the regression models of a GFM, against $0.65$--$0.97$).

\paragraph{Perturbation test.}
\label{app:perturb}
The perturbation test compares the contribution of a selected concept with the
change in the prediction when that concept alone is moved. For a cell
$\bm{x}$, a baseline $\bm{b}_j$ and the L\"owdin direction $\bm{q}_i$ of
concept $i$, the perturbed embedding
\begin{equation*}
\bm{x}'_{ij} = \bm{x} - \bigl((\bm{x}-\bm{b}_j)\cdot\bm{q}_i\bigr)\,\bm{q}_i
\end{equation*}
has the coordinate of the baseline along $\bm{q}_i$ and the coordinates of
$\bm{x}$ in every orthogonal direction. The measured change is
$d_i(\bm{x}) = f(\bm{x}) - \frac{1}{J'}\sum_{j} f(\bm{x}'_{ij})$, over
$J'=128$ of the $J$ baselines of the reported explanation and $2{,}000$ cells,
both drawn at random. For a linear model $d_i$ equals the contribution $a_i$
computed from the same baselines. For a nonlinear model the contribution
accumulates the gradient along paths on which every coordinate moves from the
baseline to the cell together, and the test moves one coordinate with the
others held at the cell, so the two agree to the extent that the model's
response to a concept does not depend on the other coordinates. The
\emph{perturbation agreement} of a model pools its selected concepts,
\begin{equation*}
1 - \frac{\sum_{i}\sum_{\bm{x}} \bigl(\tilde{d}_i(\bm{x}) - \tilde{a}_i(\bm{x})\bigr)^2}{\sum_{i}\sum_{\bm{x}} \tilde{d}_i(\bm{x})^2},
\end{equation*}
where the tilde denotes centering over the cells, the sums run over the
selected concepts and the cells, and $a_i$ is the reported contribution, from
all $J$ baselines. No scale is fitted, so a contribution that follows the
measured change but is too large or too small by a factor is penalized. The
agreement is $1$ when the two are equal at every cell for every concept and
can be negative. Pooling counts each concept in proportion to its measured
effect, so a concept that moves the prediction little, for which the ratio
taken alone is unstable, carries little weight.
Table~\ref{tab:base} gives the median over the $17$ regression models of
each GFM. For the PCBM and for IBD the coordinate is replaced along
the concept vector $\bm{c}_i$, the direction their terms refer to. For the
sparse autoencoder the activation of a feature is replaced by that of the
baseline and the embedding decoded (Appendix~\ref{app:sae}).

\paragraph{Synthetic targets.}
Each target is a weighted sum $y=\sum_k w_k z_k$ of $K$ standardized
covariates, with $10$ targets for each $K$ from two to five. The
fractions of variance are drawn from a flat Dirichlet distribution, each at
least $5\%$, the weights are their square roots, and the signs are chosen so
that no two terms offset each other. The planted share of a term is
$\mathrm{Cov}(w_k z_k, y)/\mathrm{Var}(y)$, and the planted shares sum to one.
The covariates are drawn from the continuous concepts that cover at least
$85\%$ of the cells ($39$ over California and $35$ over Texas), on the scale their concept vectors are fitted on, requiring that their concept vectors satisfy the angle
condition of Section~\ref{sec:selection} on all five GFMs and that no pair of
covariates has a rank correlation above $0.7$. \emph{Recall} is, for each
planted concept, its similarity to the closest selected concept, averaged with
the planted shares as weights. \emph{Precision} is, for each selected concept, its similarity to the
closest planted concept, averaged over the set. For the \emph{misallocated
share} we assign each selected concept to the planted concept it is most
similar to and compare the shares summed per planted concept with the planted
shares, and it is the part that would have to move. The same summed shares,
pooled over the planted concepts of all $40$ targets, give the share rank
correlation. Because the planted concept vectors satisfy the angle condition on every GFM,
the selection could return every planted set on each of them. The selected set
has a higher fidelity than the planted concepts themselves on $26$--$37$ of the
$40$ targets per GFM over California and on $23$--$37$ over Texas. Sets of the
same size ranked by sensitivity recover about as much of the composition
(recall $0.78$--$0.92$ against $0.75$--$0.93$ over California and
$0.79$--$0.96$ against $0.77$--$0.97$ over Texas).

\section{Ablations and reference points}
\label{sec:baselines}

\begin{table*}[h]
  \caption{Ablations of the selection, a post-hoc concept bottleneck model and unnamed
  reference directions, on the same models and the same baseline draw,
  each at the set size GCA selects. The two rankings skip a concept
  that violates the angle condition. Every set of directions is scored along its
  L\"owdin directions, and the PCBM by the $R^2$ of its output against the
  model's (median over the models of
  Table~\ref{tab:main}, and in parentheses the number of those models, of $17$ per
  GFM, for which GCA is higher). AE, TE, TM, PR and CL stand for
  AlphaEarth, TESSERA, TerraMind, Prithvi and Clay.
  \emph{Perturbation agreement}: centered $R^2$, at unit slope and pooled over the selected concepts, between a claimed
  contribution and the measured change in the prediction when the concept's
  coordinate is replaced by a baseline's (Appendix~\ref{app:validity}). For the PCBM the claim is its own
  predicted change under the same replacement, which moves every concept score.}
  \label{tab:base}
  \begin{center}
  \begin{small}
  \setlength{\tabcolsep}{2.5pt}
\begin{adjustbox}{max width=\linewidth}
  \begin{tabular}{llrrrrrrrrrr}
    \toprule
    & & \multicolumn{5}{c}{California} & \multicolumn{5}{c}{Texas} \\
    \cmidrule(lr){3-7}\cmidrule(lr){8-12}
    & & AE & TE & TM & PR & CL & AE & TE & TM & PR & CL \\
    \midrule
    \multicolumn{2}{l}{GCA} & $.93$ & $.91$ & $.87$ & $.89$ & $.78$ & $.95$ & $.92$ & $.88$ & $.90$ & $.86$ \\
    \midrule
    Other selections & Probing & $.83$\,{\scriptsize(16)} & $.83$\,{\scriptsize(16)} & $.74$\,{\scriptsize(17)} & $.75$\,{\scriptsize(17)} & $.71$\,{\scriptsize(16)} & $.87$\,{\scriptsize(17)} & $.83$\,{\scriptsize(17)} & $.75$\,{\scriptsize(17)} & $.80$\,{\scriptsize(16)} & $.70$\,{\scriptsize(17)} \\
    of concepts & Sensitivity & $.87$\,{\scriptsize(16)} & $.85$\,{\scriptsize(16)} & $.79$\,{\scriptsize(17)} & $.77$\,{\scriptsize(17)} & $.68$\,{\scriptsize(17)} & $.87$\,{\scriptsize(16)} & $.85$\,{\scriptsize(17)} & $.79$\,{\scriptsize(17)} & $.86$\,{\scriptsize(16)} & $.76$\,{\scriptsize(17)} \\
    \midrule
    Fitted & Post-hoc CBM & $.86$\,{\scriptsize(17)} & $.81$\,{\scriptsize(16)} & $.87$\,{\scriptsize(7)} & $.82$\,{\scriptsize(12)} & $.85$\,{\scriptsize(4)} & $.86$\,{\scriptsize(15)} & $.82$\,{\scriptsize(15)} & $.87$\,{\scriptsize(9)} & $.86$\,{\scriptsize(12)} & $.84$\,{\scriptsize(7)} \\
    \midrule
    Unnamed & Random, isotropic & $.66$\,{\scriptsize(17)} & $.41$\,{\scriptsize(17)} & $.21$\,{\scriptsize(17)} & $.21$\,{\scriptsize(17)} & $.12$\,{\scriptsize(17)} & $.60$\,{\scriptsize(16)} & $.41$\,{\scriptsize(17)} & $.22$\,{\scriptsize(17)} & $.22$\,{\scriptsize(17)} & $.10$\,{\scriptsize(17)} \\
    directions & Random, data & $.89$\,{\scriptsize(11)} & $.84$\,{\scriptsize(15)} & $.90$\,{\scriptsize(4)} & $.88$\,{\scriptsize(9)} & $.86$\,{\scriptsize(6)} & $.92$\,{\scriptsize(12)} & $.85$\,{\scriptsize(14)} & $.92$\,{\scriptsize(7)} & $.91$\,{\scriptsize(8)} & $.88$\,{\scriptsize(6)} \\
    & Principal & $.88$\,{\scriptsize(12)} & $.80$\,{\scriptsize(14)} & $.89$\,{\scriptsize(5)} & $.87$\,{\scriptsize(11)} & $.87$\,{\scriptsize(7)} & $.91$\,{\scriptsize(13)} & $.84$\,{\scriptsize(13)} & $.93$\,{\scriptsize(5)} & $.90$\,{\scriptsize(10)} & $.89$\,{\scriptsize(7)} \\
    \midrule
    Perturbation & GCA & $.93$ & $.90$ & $.88$ & $.91$ & $.89$ & $.97$ & $.93$ & $.89$ & $.94$ & $.92$ \\
    agreement & Post-hoc CBM & $.76$ & $.68$ & $.39$ & $.73$ & $.54$ & $.78$ & $.72$ & $.32$ & $.61$ & $.39$ \\
    \bottomrule
  \end{tabular}
  \end{adjustbox}
  \end{small}
  \end{center}
\end{table*}

The nearest methods either rank concepts with one score each or fit a separate
model, so Table~\ref{tab:base} is not a comparison of like with like. It
reports ablations of our selection step, a post-hoc concept bottleneck model, and unnamed
directions as reference points, each on the same trained models and at the same
set size.

\paragraph{Selection by probing and by sensitivity.}
\emph{Probing} selects the concepts whose scores best predict the target.
\emph{Sensitivity} selects those with the largest mean absolute derivative of
the model along the concept vector, the quantity whose sign TCAV counts
\citep{kim2018tcav}. Each gives one score per concept and no contribution at a
location, so we give both the same contributions as GCA and change only
which concepts are chosen. Our selection explains more on at least
$94\%$ of the models on every GFM, and the sets differ. The median overlap with
ours is $0.14$--$0.20$, and the best-probing concept is in our set for
$47$--$76\%$ of the models, over both regions. The higher fidelity is expected of a greedy fit.
What the selection
adds to a ranking is a set size determined by the data, a set without
near-duplicate directions, and a stated fraction explained.

\paragraph{Post-hoc concept bottleneck model.}
A post-hoc concept bottleneck model (PCBM) \citep{yuksekgonul2023pcbm} projects
the embedding onto the concept vectors and fits a sparse linear model on the
concept scores. To compare it with an explanation of the same model, we fit it
to the model's output rather than to the labels, choose its concepts on the
lasso path at the set size GCA selects, and refit the coefficients by
least squares. A PCBM replaces the model by a new linear predictor whose
coefficients are fitted to maximize the fidelity, whereas GCA decomposes the
trained model's attribution and fits nothing. The PCBM is within $0.10$ of our
fidelity on every GFM in both regions, and level with it or above it on TerraMind and Clay over
California. Given our concepts, its terms rank them much as our shares do (rank
correlation $0.67$--$0.96$), but they describe the model's response less well. For each selected
concept we replace the embedding's coordinate along its direction by that of a
baseline and record the change in the prediction, averaged over $128$
baselines at $2000$ cells. Our contributions agree with this measured effect
at a centered $R^2$ of $0.88$--$0.97$ (correlation $0.92$--$0.97$), as expected
of a first-order estimate along the same path. The change the PCBM predicts,
which includes the shift of every other concept score, agrees at $0.32$ to
$0.78$ (correlation $0.78$--$0.95$), and $1$--$14\%$ of its terms have the wrong
sign. The PCBM's terms thus follow where a concept acts but often overstate or
understate its effect. A concept score can stand in for any part of the embedding that is
correlated with it, so a coefficient set to reproduce the output need not
match the model's response to its concept.

\paragraph{Interpretable Basis Decomposition.}
Interpretable Basis Decomposition (IBD) \citep{zhou2018ibd} is the closest
earlier method, and we run it on the $17$ regression models of every GFM and
region with the same concept vectors, the same baselines and the number of
concepts GCA selects. IBD writes a gradient of the model as a least-squares
combination of concept vectors plus a residual and chooses the concepts
greedily by how much of the gradient they reconstruct. For an image
classifier the gradient it decomposes is the class weight vector. Our models
are nonlinear, so we decompose the analog, the mean gradient of the model over
the cells. The term of a concept is its coefficient times the displacement of
the cell from the mean baseline along the concept vector, which gives one
linear term per concept. We allow coefficients of either sign, since our
concepts are signed quantities, where IBD constrains them to be positive, and
IBD has no rule against close concept vectors.

The two methods differ in what is decomposed. IBD selects on the mean
gradient, and GCA on the attribution, the path gradient at each cell weighted
by how far the cell lies from the baselines. The sets share few concepts
(median overlap $0.14$--$0.33$ per GFM and region), and they are identical on
$6$ of the $170$ models and disjoint on $16$. The terms of IBD explain less of
the attribution. Its median fidelity is $0.40$--$0.66$ against
$0.78$--$0.95$, and ours is higher on $168$ of the $170$ models.

The terms of IBD also describe the model's response to a concept less well.
In the perturbation test above, with the coordinate replaced along the concept
vector for IBD and along the L\"owdin direction for GCA, the agreement is a
median $0.34$--$0.54$ for the terms of IBD against $0.88$--$0.97$ for our
contributions, and ours is higher on every model. A single coefficient per
concept states the same response at every cell, and the models are nonlinear.

The classifiers, explained through the predicted probability, show the same
pattern. The median fidelity of IBD is $0.11$--$0.23$ against $0.71$--$0.88$,
and ours is higher on all $190$ models. In the perturbation test the terms of
IBD agree with the measured change at $-0.15$ to $0.12$ against
$0.63$--$0.77$ for ours, and ours is higher on $188$ models. The agreement of
our contributions is lower on the classifiers than on the regression models.
It is below $0.5$ on $17$ of the $190$ classifiers and negative on two, both
for the water class in California.

\paragraph{Unnamed directions.}
The last block replaces the vocabulary by directions without names, run
through the same selection. Random directions are unit vectors with independent
standard normal entries. Directions drawn from the data are the centered,
unit-normalized embeddings of randomly chosen cells. There are as many of each
as the target has candidate concepts, from one random draw. The third kind is
the leading principal directions of the embedding. Three further draws of the
data directions, on six targets and four GFMs over California, moved the
median fidelity of a GFM by at most $0.04$ on AlphaEarth, TerraMind and Clay
and lowered it by up to $0.11$ on TESSERA. Named concepts are far above random directions. Against
directions drawn from the data or principal directions they are about equal at
the median (from $0.09$ below to $0.11$ above), and directions drawn from the
data explain more on most TerraMind and Clay models in both regions.

\section{Sparse-autoencoder comparison}
\label{app:sae}
\paragraph{Dictionaries.}
For AlphaEarth we use the BatchTopK checkpoints released with
\citet{benson2026geosae}, with $1024$ atoms and $16$ active features on
average, from three training seeds. They were trained on a global sample of
unit-norm AlphaEarth pixels, the same product as our cells, on which they
reconstruct $91$--$92\%$ of the variance of the embedding. Their TESSERA
checkpoints are for an earlier version of that model (v1, where our cells are v1.1), so we trained TESSERA
dictionaries with their code and recipe on the cell means of both regions. They reconstruct $96\%$ of the
variance on held-out $0.5^\circ$ blocks.

\paragraph{Attribution through the features.}
An SAE writes an embedding as
$\bm{x} = \bm{c}_0 + \sum_k z_k(\bm{x})\,\bm{d}_k + \bm{\varepsilon}(\bm{x})$,
where $z_k$ is the activation of feature $k$, zero for all but a few features,
$\bm{d}_k$ its decoder atom and $\bm{\varepsilon}$ the reconstruction error.
The difference $\bm{u}_j = \bm{x} - \bm{b}_j$ then splits into one term per
feature and an error term, and so does the attribution,
\begin{equation*}
\dy(\bm{x}) = \sum_k \frac{1}{J}\sum_{j=1}^{J}
\bigl(z_k(\bm{x}) - z_k(\bm{b}_j)\bigr)\,\bm{d}_k\cdot\gbar_j
\;+\; \frac{1}{J}\sum_{j=1}^{J}
\bigl(\bm{\varepsilon}(\bm{x}) - \bm{\varepsilon}(\bm{b}_j)\bigr)\cdot\gbar_j .
\end{equation*}
This is integrated gradients on the activations with the error as a further
input \citep{marks2024sparse}, averaged over data baselines, because a straight
path in the activations decodes to the straight path in the embedding. We use
the baselines and path positions of the reported explanations. The feature
terms and the error term sum to the attribution to within $10^{-9}$ of its
variance on every model. Features are added in order of the increase in
$\rho^2$ until it falls below $1\%$. For the perturbation test a feature's
activation is replaced by that of a baseline and the embedding decoded.
The selected concepts have a higher fidelity than the selected features on $13$ to $17$ of the $17$ models.
All features together account for $98$--$99\%$ of the attribution, and the same number of features as our
concepts explains $0.54$--$0.66$ of it.

\paragraph{Names.}
A selected feature has a \emph{strong} match when its activation separates a
class of our vocabulary with a folded AUROC of at least $0.8$, or has a rank
correlation of at least $0.7$ in absolute value with a continuous covariate. It
is \emph{unnamed} when the AUROC is below $0.65$, the alignment threshold of
\citet{benson2026geosae}, and the rank correlation below $0.5$. The remaining
features have a weak match. A strong match covers $29$--$40\%$ of an
explanation on AlphaEarth and $28$--$40\%$ on TESSERA.

\begin{table}[h]
  \caption{Explanations through the features of a sparse autoencoder, against
  named concepts (medians over the $17$ regression models, and over three
  dictionary seeds). \emph{At GCA}: fidelity of as many features as our set
  has concepts. \emph{All}: fidelity of the $1024$ features together.
  \emph{Unnamed}: share of the explanation on
  features that match no class or covariate of our vocabulary.}
  \label{tab:sae}
  \begin{center}
  \begin{small}
  \setlength{\tabcolsep}{3pt}
\begin{adjustbox}{max width=\linewidth}
  \begin{tabular}{llrrrrrrr}
    \toprule
    & & \multicolumn{2}{c}{Concepts} & \multicolumn{5}{c}{SAE features} \\
    \cmidrule(lr){3-4}\cmidrule(lr){5-9}
    & & Set & $\rho^2$ & Set & $\rho^2$ & At GCA & All & Unnamed \\
    \midrule
    AlphaEarth & CA & $5$ & $.93$ & $17$ & $.83$ & $.56$ & $.98$ & $.09$ \\
               & TX & $4$ & $.95$ & $14$ & $.84$ & $.54$ & $.98$ & $.10$ \\
    TESSERA    & CA & $5$ & $.91$ & $15$ & $.85$ & $.66$ & $.99$ & $.16$ \\
               & TX & $5$ & $.92$ & $13$ & $.88$ & $.65$ & $.99$ & $.15$ \\
    \bottomrule
  \end{tabular}
  \end{adjustbox}
  \end{small}
  \end{center}
\end{table}

\section{Further Case Studies}
\label{app:futher_cases}
\subsection{Attribution regimes of land-surface temperature}
\label{app:lstregimes}
\begin{figure}[h]
  \begin{center}
  \includegraphics[width=0.7\columnwidth]{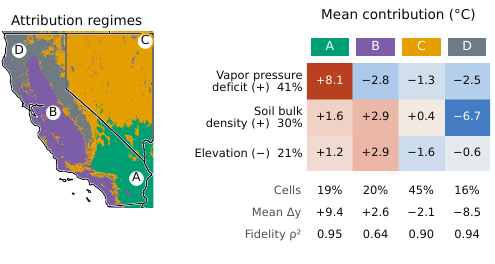}
  \end{center}
  \caption{Attribution regimes of the model of annual mean daytime
  land-surface temperature on
  AlphaEarth over California. Left: the cells clustered by the contributions of
  the three selected concepts, with four regimes chosen by the
  Cali\'nski--Harabasz index. Each letter marks the largest patch of its
  regime. Right: the mean contribution of each concept in each regime, relative
  to its mean over the region, with its share. A positive contribution on a
  $(-)$ concept means that the regime is low on that concept. The rows below
  give each regime's fraction of the cells, its mean attribution and its
  fidelity.}
  \label{fig:regimes}
\end{figure}

Grouping the cells by their contributions (Section~\ref{sec:regimes}) shows
where the explanation holds (Figure~\ref{fig:regimes}). Over the south-eastern
deserts vapor pressure deficit has the largest
contribution and raises the prediction by $8\,^\circ$C, and the three concepts explain
$95\%$ of the attribution there. Over the cold, wet ranges of the north coast
and the Sierra Nevada soil bulk density has the largest, and light
soil lowers the prediction by $7\,^\circ$C, with a fidelity of $0.94$. Over
the interior east of the Sierra Nevada the fidelity is $0.90$. Over
the Central Valley and the coastal lowlands the contributions are small
(about $3\,^\circ$C each) and partly cancel, and the fidelity is $0.64$, which the global figure of $0.92$ does not show. Uneven
fidelity is not particular to this model, and suggests the importance of understanding how fidelity may vary over space.

\begin{figure}[h]
  \begin{center}
  \includegraphics[width=0.7\columnwidth]{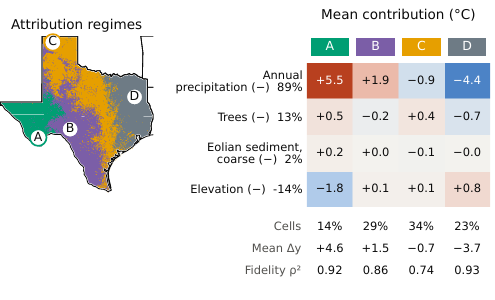}
  \end{center}
  \caption{Attribution regimes of the model of annual mean daytime
  land-surface temperature on AlphaEarth over Texas, with its four selected
  concepts, as Figure~\ref{fig:regimes}.}
  \label{fig:regimestx}
\end{figure}

The model of the same target over Texas selects different concepts and shows
the same pattern (Figure~\ref{fig:regimestx}). Annual precipitation holds
$89\%$ of the attribution variance, and the regimes follow the gradient from
the dry west to the wet east. Over the Trans-Pecos low precipitation raises the
prediction by $5.5\,^\circ$C and high elevation lowers it by $1.8\,^\circ$C,
with a fidelity of $0.92$. Over east Texas high precipitation lowers the
prediction by $4.4\,^\circ$C, with a fidelity of $0.93$. Over the Panhandle and
the central band between them the contributions are below $1\,^\circ$C, and the
fidelity is $0.74$ against $0.90$ for the whole region.

\subsection{Misleading names}
\label{app:names}
A faithful and stable explanation can name a concept with no physical bearing
on the target. A different target, the annual amplitude of land-surface
temperature (warmest minus coldest month) over California, is explained at $\rho^2=0.89$ on Prithvi, and the explanation is reproduced in every baseline draw. Day and night
land-surface temperature are withheld for this target. The leading concept is travel time to the
nearest city ($58\%$), and the predicted amplitude grows with it,
although the climate
concepts are candidates and the AlphaEarth and TerraMind models lead with
mean dewpoint ($33$--$39\%$). However, remoteness does not \textit{cause} the
seasonal swing. The cities often lie on the coast and in the low valleys, and the
remote cells are the high, dry interior, where dry air and clear skies make
summers hotter and winters colder at the surface.  A name states which labeled direction the model follows, not a physical mechanism, and reading an explanation therefore requires domain knowledge.

\subsection{Relative evapotranspiration}
\label{app:relet}
\label{app:regimes}

Relative evapotranspiration is the ratio of actual to potential
evapotranspiration (TerraClimate). On AlphaEarth over California, with the
evapotranspiration and precipitation concepts withheld, five concepts explain
$94\%$ of the attribution. Soil moisture ($39\%$) and soil water capacity
($29\%$) raise the prediction and vapor pressure deficit ($21\%$) lowers it.
Every GFM describes the same moisture gradient, through different concepts
(Table~\ref{tab:relet}). Soil moisture leads on AlphaEarth ($39\%$), soil water
capacity on TESSERA ($43\%$), and soil pH on TerraMind, Prithvi and Clay ($27$--$43\%$), lowering the
prediction where soils are alkaline. Alkaline soils form where evaporation
exceeds rainfall, so soil pH tracks the gradient without causing it. Each
explanation is faithful to its own model, and the difference is in how the
models use their embeddings.

\begin{table*}[h]
  \caption{Relative evapotranspiration over California. \emph{Leading
  concepts}: the four largest shares, with the direction in which the concept
  moves the prediction ($+$ raises, $-$ lowers).}
  \label{tab:relet}
  \begin{center}
  \begin{small}
\begin{adjustbox}{max width=\linewidth}
  \begin{tabular}{lrrrp{0.62\textwidth}}
    \toprule
    GFM & CV $R^2$ & $\rho^2$ & Set size & Leading concepts \\
    \midrule
    AlphaEarth & $0.95$ & $0.94$ & $5$ & Soil moisture ($39\%$, $+$), soil water capacity ($29\%$, $+$), vapor pressure deficit ($21\%$, $-$), saline lake sediment lithology ($4\%$, $-$) \\
    TESSERA    & $0.94$ & $0.87$ & $4$ & Soil water capacity ($43\%$, $+$), surface runoff ($33\%$, $+$), elevation ($7\%$, $+$), warm upper slope ($4\%$, $+$) \\
    TerraMind  & $0.93$ & $0.87$ & $8$ & Soil pH ($27\%$, $-$), surface runoff ($18\%$, $+$), vapor pressure deficit ($13\%$, $-$), soil water capacity ($11\%$, $+$) \\
    Prithvi    & $0.92$ & $0.90$ & $5$ & Soil pH ($43\%$, $-$), soil water capacity ($27\%$, $+$), vapor pressure deficit ($19\%$, $-$), grass (Dynamic World) ($1\%$, $+$) \\
    Clay       & $0.91$ & $0.75$ & $5$ & Soil pH ($28\%$, $-$), vapor pressure deficit ($17\%$, $-$), soil water capacity ($14\%$, $+$), canopy cover (GEDI) ($14\%$, $+$) \\
    \bottomrule
  \end{tabular}
  \end{adjustbox}
  \end{small}
  \end{center}
\end{table*}

\subsection{Wildfire exposure and risk}
\label{app:wildfire}

Two layers of Wildfire Risk to Communities \citep{scott2020wrc} are also
outside the $17$ targets and the summary numbers. \emph{Exposure} is $1$ on
burnable land and lower on non-burnable land, decreasing with distance from
burnable fuel. \emph{Risk to potential structures} combines the simulated
annual probability of burning with the expected loss of a hypothetical
structure at the simulated fire intensity. Both are outputs of models built
from fuels, weather and topography, so a concept here is what the embedding
model follows to reproduce the layer.

\begin{figure}[h]
  \centering
    \includegraphics[width=0.8\textwidth]{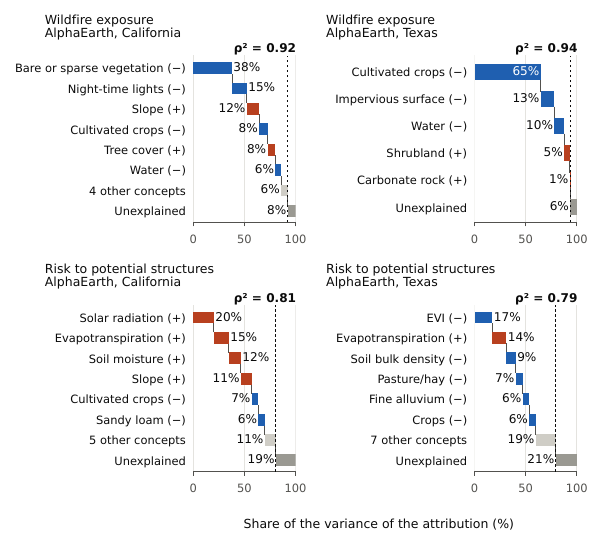}
    \caption{Shares of the selected concepts for wildfire exposure (top) and
  risk to potential structures (bottom) on AlphaEarth, over California (left)
  and Texas (right). Beyond six concepts the smaller ones are summed into one
  light bar. Bars and colors as in Figure~\ref{fig:shares}.}
    \label{fig:wildfire}
\end{figure}

\begin{table*}[h]
  \caption{Wildfire exposure on every GFM. \emph{Leading concepts}:
  the three largest shares, with the direction in which the concept moves the
  prediction ($+$ raises, $-$ lowers).}
  \label{tab:exposure}
  \begin{center}
  \begin{small}
  \begin{adjustbox}{max width=\linewidth}
  \begin{tabular}{llrrrp{0.52\textwidth}}
  \toprule
  Region & GFM & CV $R^2$ & $\rho^2$ & Set size & Leading concepts \\
  \midrule
  California & AlphaEarth & $0.62$ & $0.92$ & $10$ & Bare or sparse vegetation ($38\%$, $-$), night-time lights ($15\%$, $-$), slope ($12\%$, $+$) \\
   & TESSERA & $0.62$ & $0.81$ & $10$ & Peak NDVI ($18\%$, $+$), shrub and scrub ($15\%$, $+$), grassland ($8\%$, $+$) \\
   & TerraMind & $0.62$ & $0.82$ & $12$ & Trees ($10\%$, $+$), bare ground ($10\%$, $-$), peak NDVI ($10\%$, $+$) \\
   & Prithvi & $0.61$ & $0.78$ & $8$ & Daytime land-surface temperature ($21\%$, $-$), shrub and scrub ($14\%$, $+$), trees ($10\%$, $+$) \\
   & Clay & $0.60$ & $0.73$ & $9$ & Trees ($16\%$, $+$), shrub and scrub ($14\%$, $+$), bare ground ($10\%$, $-$) \\
  \addlinespace
  Texas & AlphaEarth & $0.61$ & $0.94$ & $5$ & Cultivated crops ($65\%$, $-$), impervious surface ($13\%$, $-$), water ($10\%$, $-$) \\
   & TESSERA & $0.66$ & $0.92$ & $4$ & Cultivated crops ($67\%$, $-$), population density ($12\%$, $-$), water ($8\%$, $-$) \\
   & TerraMind & $0.63$ & $0.94$ & $5$ & Cropland ($53\%$, $-$), shrub and scrub ($12\%$, $+$), water ($11\%$, $-$) \\
   & Prithvi & $0.62$ & $0.91$ & $3$ & Cultivated crops ($71\%$, $-$), built-up ($12\%$, $-$), water ($8\%$, $-$) \\
   & Clay & $0.61$ & $0.93$ & $4$ & Cropland ($59\%$, $-$), shrub and scrub ($20\%$, $+$), water ($8\%$, $-$) \\
  \bottomrule
\end{tabular}

  \end{adjustbox}
  \end{small}
  \end{center}
\end{table*}

\begin{table*}[h]
  \caption{Risk to potential structures on every GFM. Columns as in
  Table~\ref{tab:exposure}.}
  \label{tab:rps}
  \begin{center}
  \begin{small}
  \begin{adjustbox}{max width=\linewidth}
  \begin{tabular}{llrrrp{0.52\textwidth}}
  \toprule
  Region & GFM & CV $R^2$ & $\rho^2$ & Set size & Leading concepts \\
  \midrule
  California & AlphaEarth & $0.67$ & $0.81$ & $11$ & Solar radiation ($20\%$, $+$), evapotranspiration ($15\%$, $+$), soil moisture ($12\%$, $+$) \\
   & TESSERA & $0.65$ & $0.72$ & $11$ & Albedo ($15\%$, $-$), shrub and scrub ($14\%$, $+$), bare ground ($10\%$, $-$) \\
   & TerraMind & $0.63$ & $0.74$ & $11$ & Shrub and scrub ($15\%$, $+$), peak NDVI ($11\%$, $+$), travel time to nearest city ($8\%$, $-$) \\
   & Prithvi & $0.61$ & $0.78$ & $13$ & Bare ground ($13\%$, $-$), shrubland ($13\%$, $+$), solar radiation ($11\%$, $+$) \\
   & Clay & $0.57$ & $0.62$ & $9$ & Shrubland ($18\%$, $+$), peak NDVI ($14\%$, $+$), albedo ($9\%$, $-$) \\
  \addlinespace
  Texas & AlphaEarth & $0.63$ & $0.79$ & $13$ & EVI ($17\%$, $-$), evapotranspiration ($14\%$, $+$), soil bulk density ($9\%$, $-$) \\
   & TESSERA & $0.64$ & $0.75$ & $12$ & Evapotranspiration ($16\%$, $-$), mean air temperature ($12\%$, $-$), foliage height diversity ($7\%$, $-$) \\
   & TerraMind & $0.59$ & $0.70$ & $13$ & EVI ($12\%$, $-$), foliage height diversity ($9\%$, $-$), evapotranspiration ($7\%$, $-$) \\
   & Prithvi & $0.54$ & $0.75$ & $12$ & Colluvial sediment ($18\%$, $+$), dewpoint ($11\%$, $-$), grassland ($10\%$, $+$) \\
   & Clay & $0.50$ & $0.53$ & $15$ & EVI ($15\%$, $-$), evapotranspiration ($6\%$, $-$), shrub and scrub ($5\%$, $+$) \\
  \bottomrule
\end{tabular}

  \end{adjustbox}
  \end{small}
  \end{center}
\end{table*}

Over Texas, exposure is explained by what cannot burn
(Table~\ref{tab:exposure}). Cultivated crops lower it on every GFM
($53$--$71\%$) and open water on every GFM ($8$--$11\%$), and on AlphaEarth,
TESSERA and Prithvi developed land follows (impervious surface, population
density or built-up).
Cultivated land, open water and developed land are non-burnable in the fuel
data, so the models recover how the layer is defined, with three to five
concepts and $\rho^2$ of $0.91$--$0.94$. Over California no single concept
dominates outside AlphaEarth, where bare land lowers exposure ($38\%$). On the other four GFMs
vegetation raises it, through shrub, trees or NDVI, with eight to $12$ concepts and
$\rho^2$ of $0.73$--$0.92$ over the five.

Risk to potential structures is harder (Table~\ref{tab:rps}). The models are
less accurate (cross-validated $R^2$ of $0.50$--$0.67$), the explanations are
longer ($9-15$ concepts) and less faithful ($\rho^2$ of $0.53$--$0.81$),
and no concept holds more than $20\%$. Shrubland raises the prediction among
the three leading concepts on four GFMs over California, and EVI lowers it on three
over Texas, but the leading concepts otherwise differ between the models
(Figure~\ref{fig:wildfire}). The explanation of this target is diffuse, which
fidelity reports.

\subsection{Extending a hazard designation: where models disagree and why}
\label{app:fhsz}

This section gives the details of the hazard-zone case of Section~\ref{sec:transfer}
(Figure~\ref{fig:fhszmain}), the explanations of the three GFMs not shown
there, and the checks of its reading. The Fire Hazard Severity Zones are a
regulatory map that the state adopts for the land it is responsible for (the
State Responsibility Area, SRA) \cite{calfire_fhsz_2025}.

\paragraph{Models.}
On the $20{,}675$ cells that fall in an SRA zone we train, for each GFM, a
classifier of the Very High class against the High and Moderate classes ($41\%$
positive), as in Section~\ref{sec:setup}. The cross-validated AUC is
$0.92$--$0.93$. The map is itself the output of a model of fuels, terrain and
fire weather, so a concept here is what the embedding model follows to
reproduce the designation. Each model is trained on the cells that have its
embedding, and the comparisons below use the $19{,}593$ training cells that
have all five.

\paragraph{Results.}
We apply the five models to the cells of the study region outside the SRA zones. On the training
cells their predicted probabilities correlate at $0.93$ on average. On the
$98{,}636$ other cells the correlation is $0.85$, and on $16\%$ of them some
models rate the cell Very High and others do not. We examine the NLCD Evergreen Forest class. This forest has a median
elevation of $1{,}979$\,m, against $531$\,m for the training cells, of which
$1.4\%$ lie above $2$\,km. Up to $1.5$\,km the mean ratings of the five models
are within $0.06$ of one another. Above $2$\,km the AlphaEarth model produces a mean probability of
$0.22$, Clay at $0.48$ and the other three at $0.35$--$0.41$
(Figure~\ref{fig:fhszmain}a).

\begin{figure*}[h]
  \begin{center}
  \includegraphics[width=0.72\textwidth]{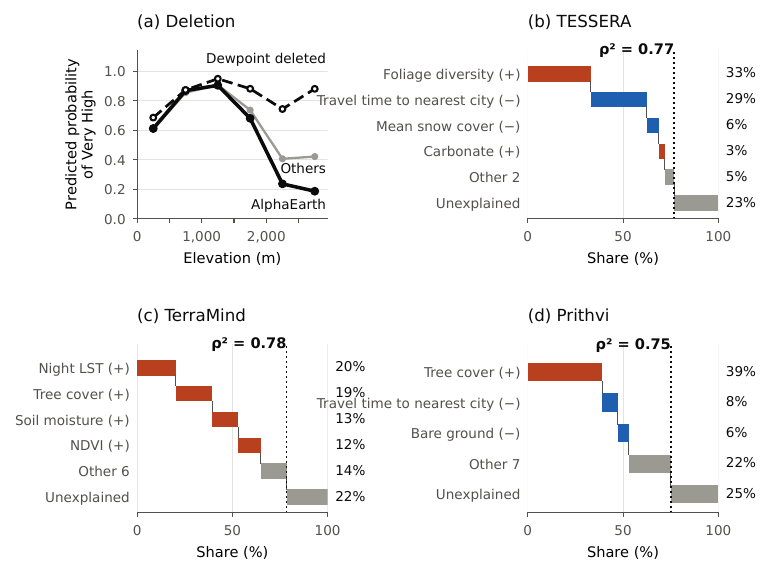}
  \end{center}
  \caption{The hazard-zone case, continued from Figure~\ref{fig:fhszmain}.
  (a) The AlphaEarth model's mean rating of unmapped Evergreen Forest (NLCD) by elevation before
  and after the dewpoint direction is deleted from its embeddings, against the
  mean of the other four models. (b)--(d) Explanations of the three models not shown
  in Figure~\ref{fig:fhszmain}, as there. }
  \label{fig:fhsz}
\end{figure*}

We explain each model on these forest cells, with baselines drawn from the
training cells, so that the attribution is the rating relative to a typical
training cell. The cells explained lie outside the training area, so we use
concept vectors fitted on every cell of the entire region, which covers them, and not
the vectors fitted on the training cells alone (Appendix~\ref{app:concepts}).
The AlphaEarth model's explanation is led by mean dewpoint ($55\%$ of a fidelity of
$0.89$ with five concepts), followed by tree cover in 2000 ($29\%$). The contribution
of dewpoint rises with the dewpoint of the cell, so the model rates cold, high
forest lower. The Clay model's explanation is led by the tree class of Dynamic World ($26\%$ of $0.62$
with eight concepts), with foliage height diversity second
($20\%$). On these cells the rank correlation with elevation is $-0.92$ for dewpoint
and $-0.32$ for foliage height diversity. The model that rates high forest lowest thus follows a concept that is
close to elevation itself, and the model that rates it highest follows the
vegetation. Two of the other three models are also led by vegetation concepts, foliage
height diversity on TESSERA ($33\%$, with travel time to the nearest city at
$29\%$) and tree cover in 2000 on Prithvi ($39\%$). The TerraMind model is led by
night-time land-surface temperature ($20\%$), with tree cover in 2000 at $19\%$
(Figure~\ref{fig:fhsz}b--d). Above $2$\,km the AlphaEarth model rates $20\%$ of the forest cells Very High
(probability at least $0.5$) and Clay $47\%$, and the two disagree on
$31\%$ of them.

\paragraph{Validation.}
Two checks support this reading. First, deleting the dewpoint direction from
the AlphaEarth embeddings raises its mean rating above $2$\,km from $0.22$ to
$0.78$, above the other four, and the same deletion changes theirs by
$0.02$--$0.11$ (Figure~\ref{fig:fhsz}a).
Second, with the concept vectors fitted on the training cells alone, dewpoint
again leads the AlphaEarth explanation ($41\%$ of a fidelity of $0.91$). In the
explanations of the other four above, no elevation concept is selected, and their temperature concepts
are night-time land-surface temperature on TerraMind ($20\%$), mean air temperature on Clay ($6\%$) and a small vapor pressure deficit term on Prithvi ($2\%$).

\end{document}